\documentclass{article}
\usepackage{arxiv}
\usepackage[utf8]{inputenc}
\usepackage[T1]{fontenc}
\usepackage{mathptmx}

\usepackage{amsmath,amssymb,amsfonts}
\usepackage{bm}
\usepackage[normalem]{ulem}
\usepackage{graphicx}
\usepackage{booktabs,array,multirow}
\usepackage[table]{xcolor}
\usepackage{textcomp}
\usepackage{microtype}
\usepackage{caption}
\usepackage{cite}
\usepackage[hidelinks]{hyperref}
\DeclareMathOperator*{\argmin}{arg\,min}
\DeclareMathOperator*{\argmax}{arg\,max}
\DeclareRobustCommand{\second}[1]{\underline{#1}}
\DeclareRobustCommand{\third}[1]{{\setlength{\ULdepth}{1.8pt}\dashuline{#1}}}
\newcolumntype{C}[1]{>{\centering\arraybackslash}m{#1}}
\newcommand{\tablefont}{\fontsize{8}{10}\selectfont\setlength{\tabcolsep}{3pt}\setlength{\aboverulesep}{0pt}\setlength{\belowrulesep}{0pt}\renewcommand{\arraystretch}{1.2}}
\newcommand{\notefont}{\fontsize{8}{9.5}\selectfont}
\renewcommand{\shorttitle}{Balancing Accuracy and Efficiency in Time Series Foundation Model Selection}
\hypersetup{pdftitle={Balancing Accuracy and Efficiency in Time Series Foundation Model Selection},pdfauthor={Bilel Abderrahmane Benziane, Xavier Schepler}}

\title{Balancing Accuracy and Efficiency in Time Series Foundation Model Selection}
\author{Bilel Abderrahmane Benziane \\
  Independent Researcher \\
  \texttt{babenziane@generixgroup.com}
  \And
  Xavier Schepler \\
  Independent Researcher \\
  \texttt{xschepler@generixgroup.com}}
\date{}

\begin{document}
\maketitle

\begin{abstract}
Time-series foundation models can produce accurate zero-shot forecasts, yet no individual model is best for all series. Approaches that choose or average the predictions of multiple such models yield even more accurate forecasts, but they must run all candidate models for every forecast, so their cost increases with the number of candidates. We propose CATS (Cost-Aware Time-series Selector), a selector that, based on characteristics of a series, decides which models to run before any model has been run. A confidence mechanism allows the cost to be traded off against error: if the selector is confident, just one model is run; otherwise, a small average of models is run. The characteristics used by the selector are selected with their computation time in mind, so that only characteristics that ``pay for themselves'' are retained. Furthermore, we train the selector on synthetic series only, thereby avoiding the cost of the training phase, which would have to be repeated whenever new series are to be forecast. We compare CATS with TimeRouter on GIFT-Eval and fev-bench, using the same set of candidate models. CATS outperforms TimeRouter on CRPS (GIFT-Eval) and on MASE (fev-bench), and ties with the published selectors on the remaining measures, all at a comparatively low running time. When trained on synthetic series only, CATS remains competitive with TimeRouter on both benchmarks.
\end{abstract}
\keywords{time series forecasting \and foundation models \and model selection \and meta-learning \and inference efficiency}

\section{Introduction}\label{sec:1}

Statistical methods for forecasting time series can be traced to the 1920's, when autoregressive models were fitted to actual series \cite{r1}. See \cite{r2} for a more complete historical review. Exponential smoothing was proposed for forecasting inventory requirements in the 1950's \cite{r3}, and the ARIMA methodology, described in 1970 \cite{r4}, has served as a benchmark ever since.

Because of the availability of large amounts of data and powerful computers, much current interest in time series forecasting focuses on ``deep learning'' techniques. Recurrent neural networks have proved popular \cite{r5}, as have convolutional and other ``attention''-based networks (for example, for probabilistic forecasting of electricity demand \cite{r6}). For forecasting product demand in supply chains, the potential of such approaches has been investigated for unstable demand patterns \cite{r7}, with explanatory variables \cite{r8}, and in combination with optimization to cope with uncertain demand \cite{r9}. Larger networks do not necessarily give better forecasts: although the extra parameters reduce the forecast error for stable series, they increase computation time for all series \cite{r10}.

During the past few years, foundation models for time series forecasting have attracted considerable interest. A foundation model is pretrained on a large corpus of series, then used to forecast other series without further training. The first such models were Chronos \cite{r11}, TimesFM \cite{r12} and Moirai \cite{r13}. More recent proposals include Chronos-2 \cite{r14}, Sundial \cite{r15}, FlowState \cite{r16} and PatchTST-FM \cite{r17} (the four foundation models we consider here), and, very recently, Timestral \cite{r18}. Several benchmarks have been created to compare foundation models on a wide range of data sets, including GIFT-Eval \cite{r19} and fev-bench \cite{r20}.

No foundation model outperforms all others on every series \cite{r21,r22}, so greater accuracy is likely to be achieved not by identifying the best individual model, but by maintaining a repertoire of models and selecting or combining them for each series. The concept predates foundation models: combinations of methods won top places in the M4 competition \cite{r23}, and characteristics of the series to be forecast were exploited to choose \cite{r24} or to weight \cite{r25} forecasts from different classical methods. In previous work, we selected a forecasting method at run time with double deep reinforcement learning \cite{r26}. For foundation models, a variety of routing and combination schemes have been proposed. TimeRouter presents summary statistics of the series to be forecast and the candidates' forecasts to a trained classifier, and resorts to an ensemble if the classifier's confidence is low \cite{r21}. TSOrchestra determines combination weights by constrained optimization \cite{r27}. Synapse weights the candidates according to their most recent errors, measured over a moving window \cite{r28}. With ZooCast, each candidate model is represented by an embedding, and models are selected on the basis of similarity \cite{r22}. FairAMO demonstrates that, although the gain from such ``orchestration'' over the best single model is limited by the set of candidates, it can be substantial \cite{r29}.

Running several models improves accuracy, but at an additional cost. Almost all such approaches require predictions from all candidates before deciding which to use or how to combine them, and some also run the candidates over previous windows to evaluate their most recent performance \cite{r21,r27,r29}. The number of model executions per prediction therefore increases with the size of the pool. If a single forecasting system is applied to many series, the overhead can become significant and offset some of the gains from model selection.

In this paper we examine whether a selector based solely on characteristics of the series can achieve similar accuracy at reduced cost. The selector, which we call CATS (Cost-Aware Time-series Selector), determines which models to execute prior to executing any of them. Our contributions are as follows.

\begin{enumerate}
\item \textbf{A selector based on characteristics of the series, together with a confidence mechanism.} If the selector is confident, only the best model is run. Otherwise, a small combination of the most probable models is run. The mechanism allows a trade-off between error and execution time.
\item \textbf{Cost-sensitive selection of characteristics.} Characteristics are discarded sequentially, beginning with those that consume most computation time relative to the improvement they provide.
\item \textbf{A selector trained on simulated series (CATS-Syn).} To train the selector, the candidate models typically must be run over previous windows of the new series and the selector fitted to the outcomes. This procedure must be repeated each time a new set of series is forecast. We investigate whether training on simulated series can eliminate this training cost.
\end{enumerate}

Related work is reviewed in section~\ref{sec:2}. The approach is described in section~\ref{sec:3} and the experiments in section~\ref{sec:4}. Principal results and costs, ablation studies and further analysis are reported in section~\ref{sec:5}. Limitations are discussed in section~\ref{sec:6} and conclusions drawn in section~\ref{sec:7}.

\section{Related Work}\label{sec:2}

There are three types of cost associated with using a selector of forecasting models. First, there is the cost of computing the characteristics of each series that form the input to the selector. Second, there is the cost of running the candidate base models, which will increase with the number of models run for each series. Third, there is the cost of training the selector, which typically involves running each candidate on past data for the series to be forecast. Each of our three contributions is aimed at reducing one of these costs. In Sections~\ref{sec:2.1}, \ref{sec:2.2} and \ref{sec:2.3} we review the work on each cost in turn, and conclude each section with the gap this paper fills.

\subsection{Series characteristics and their cost}\label{sec:2.1}

Selecting an algorithm based on measurable properties of the problem instance was coined the algorithm selection problem in 1976 \cite{r30}. For forecasting, the concept became known as meta-learning: a model is learned from a set of reference series to predict, from properties of a series, which forecasting method will work best for it \cite{r31}. FFORMS implements this approach using a random forest \cite{r24}. Only the selected method is fitted to a new series, so the approach is much quicker than a combination, with little penalty in accuracy. FFORMA also uses properties of the series, but fits gradient-boosted trees to determine combination weights for a pool of nine methods; it was the runner-up in the M4 competition \cite{r25,r23}. The properties used in such work typically come from general-purpose packages like tsfeatures \cite{r32} and tsfresh \cite{r33}.

In all of these approaches, the properties are assumed to be costless. FFORMS and FFORMA use a small set of properties selected by eye from the literature \cite{r24,r25}, and the time they take to calculate is not considered part of the selection problem. General-purpose packages provide hundreds of properties, however, and some are much more costly to calculate than others. For traditional candidate methods, the cost of calculating properties is trivial compared with fitting the methods. For foundation-model candidates, it is not, because the properties of each series must be calculated before every forecast.

\textbf{Gap addressed in this paper.} We are not aware of any study that selects the properties of a forecasting-model selector by trading off the time each property takes to calculate against its contribution to the selector's accuracy. In existing selectors, the properties are pre-specified and their cost is disregarded. Here we select properties in a cost-aware way.

\subsection{Selecting foundation models and the cost of running them}\label{sec:2.2}

Since no foundation model is best for all series, some systems maintain a pool of foundation models and select or combine their forecasts. Almost all make the decision after the candidates have been run. Synapse combines the candidates in proportion to their recent performance in the same context \cite{r28}. TSOrchestra learns combination weights over past windows by constrained optimization, and then adjusts them with a fine-tuned language model \cite{r27}. In MoiraiAgent \cite{r34} and TimeCopilot \cite{r35}, a language model helps select or combine the candidates. With a fixed set of candidate forecasts, FairAMO demonstrates that the potential benefit of such systems is limited by the complementarity of the candidates, and that only a few recent windows of history are informative \cite{r29}.

TimeRouter is most similar to our work \cite{r21}. One-vs-all gradient-boosted classifiers \cite{r36} score each candidate based on statistics of the context, the candidates' errors on the end of the context, and the candidates' forecasts. If the difference between the top two scores and the disagreement among the forecasts exceed thresholds, a gate selects the highest-scoring model. Otherwise, it returns an average of the candidates weighted by their recent errors. Thus, TimeRouter does exploit the confidence of its classifier to decide between a single model and a combination. But because the classifier's inputs include the candidates' forecasts and recent errors, all candidates must be run (on the forecast window and on the end of the context) before the gate can be applied. The confidence determines which forecast to use, not which models to run.

A handful of approaches decide which candidates to run. ZooCast embeds each model in a ``zoo,'' ranks the models for each task according to their similarity to the task, and runs the top model or a fixed number of top models (three or five in the reported experiments) \cite{r22}. The number of models to run is predetermined and does not depend on the confidence of the ranking. FAME routes each series in a retail application to a small budgeted set of experts from a representation of the series' forecastability \cite{r37}. It averages the two most likely experts and omits one if its weight is small. Although this effectively varies the number of experts, FAME was designed for statistical and machine learning experts trained on the target data, not for foundation models.

\textbf{Gap addressed in this paper.} Existing methods for foundation models either run every candidate before deciding, as TimeRouter, TSOrchestra and Synapse do, or decide beforehand but always run the same number of models, as ZooCast does. None of them decides, before any foundation model is run, how many models a given series needs. Yet this is where the cost can be saved: an easy series needs one model, while a hard series may gain from a blend. CATS and its confidence mechanism address this gap. CATS is a classifier on series characteristics, and its top probability serves as its confidence. When it is confident, one model is run. When it is unsure, the few most likely models are run and blended. The number of models run, and therefore the cost, adapts to each series.

\subsection{Training data for the selector}\label{sec:2.3}

A selector must be trained before it is used. Its training data are usually the errors of the candidate models on past windows of the series to be forecast, and for foundation models this means running every candidate on every training window. TimeRouter, for instance, is trained on the candidates' forecasts for about 155,000 windows of the GIFT-Eval training split \cite{r21}, while TSOrchestra and the per-dataset choice studied by FairAMO are fitted on past windows of each target dataset \cite{r27,r29}. For methods fitted to the target data, these runs must be repeated for each new collection of series. TimeRouter is trained only once, but it needs a large training set of real series with the forecasts of every candidate.

Synthetic series are a common answer to scarce data. FFORMS adds series simulated from fitted exponential smoothing and ARIMA models to its training set \cite{r24}. GRATIS generates series with chosen feature values \cite{r38}. Several foundation models are pretrained partly or entirely on synthetic series, for example Chronos \cite{r11} and ForecastPFN \cite{r39}. In all these works, synthetic series either supplement real series or train the forecaster itself.

\textbf{Gap addressed in this paper.} As far as we know, no work has trained a selector of foundation models on synthetic series only. Such a selector needs no history of the target data, so the training cost is not paid again for every new collection of series. CATS-Syn, our selector trained on synthetic series only, tests whether this works, and at what loss of accuracy.

\section{Methodology}\label{sec:3}

Given the history of a series and a forecast horizon, CATS returns a probabilistic forecast built from a pool of pretrained foundation models, and it decides which of these models to run before running any of them. Its core is a classifier that maps cheap characteristics of the series to one probability per model, followed by a confidence rule that turns these probabilities into either a single model or a small weighted blend. All the choices the method needs are made offline, on training and validation windows.

\begin{figure}[!htbp]
\centering
\includegraphics[width=0.86\textwidth]{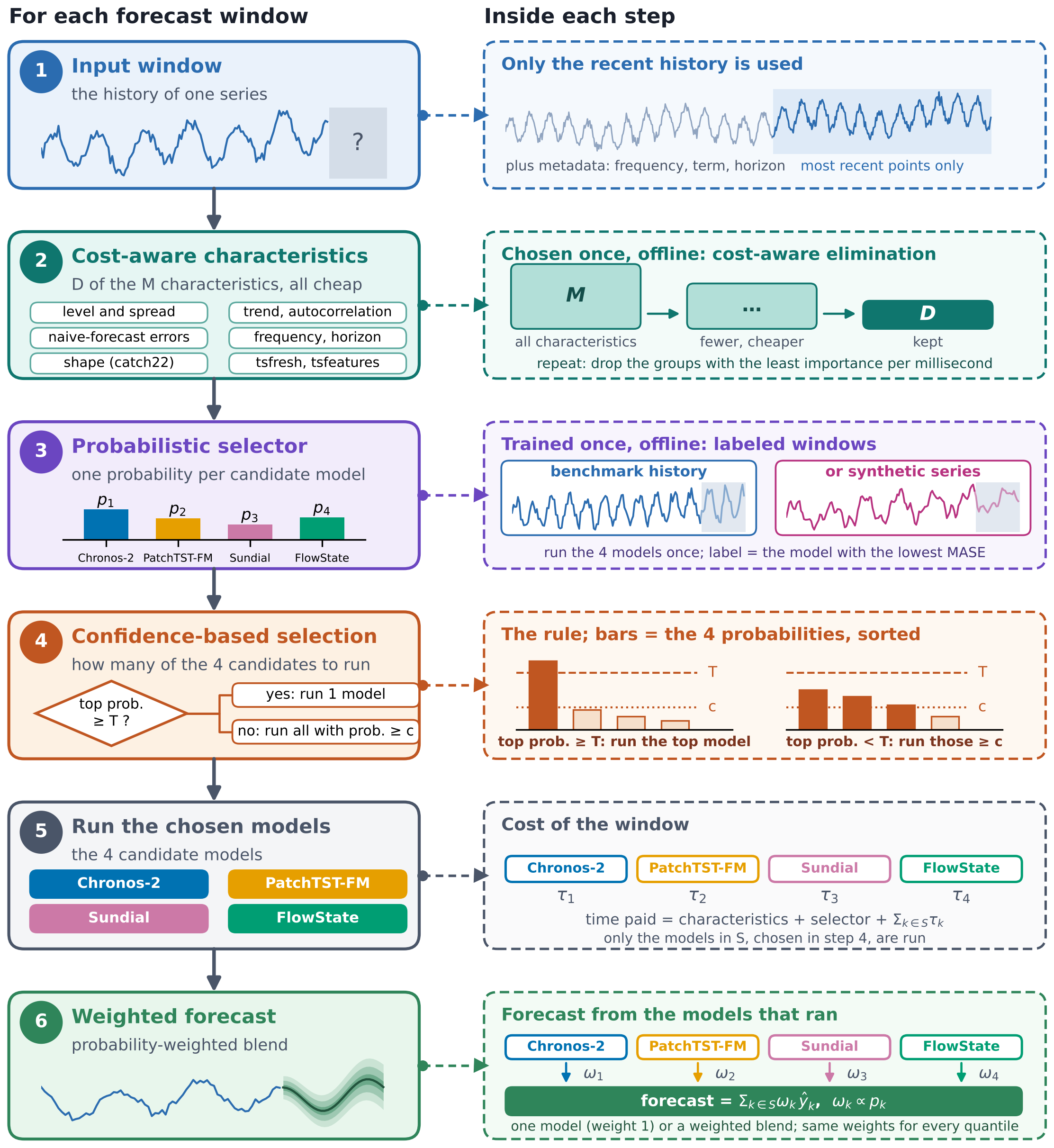}
\caption{Overview of CATS. Left: the six steps applied to every forecast window, with four candidate models; no foundation model is run before the confidence-based selection (4) has decided which ones to run. Right: what happens inside each step. The $D$ characteristics (2) are chosen once, out of $M$, by cost-aware elimination, the selector (3) is trained once on labeled windows from the benchmark history or from synthetic series, and the thresholds $T$ and $c$ (4) are chosen on validation windows. Bar heights are illustrative; measured values are reported in Section~\ref{sec:5}.}
\label{fig:1}
\end{figure}

Figure~\ref{fig:1} shows the steps for one forecast window on the left and what happens inside each step on the right. Section~\ref{sec:3.1} states the problem and the two quantities we trade off, accuracy and cost. Section~\ref{sec:3.2} describes the characteristics and the cost-aware elimination that reduces them from $M$ to $D$. Section~\ref{sec:3.3} presents the selector. Section~\ref{sec:3.4} gives the two sources of its training labels, the history of the benchmark and synthetic series. Section~\ref{sec:3.5} gives the confidence rule and the blend.

\subsection{Problem setting}\label{sec:3.1}

Let $f_1,\dots,f_K$ be a pool of $K$ pretrained forecasting models, with $K=4$ in our experiments. A forecast window is given by the history $\mathbf{x}=(x_1,\dots,x_L)$ of a series and a horizon $H$. For every quantile level $q$ in $\mathcal{Q}=\{0.1,0.2,\dots,0.9\}$, model $k$ returns a forecast $\hat{\mathbf{y}}^{(q)}_k\in\mathbb{R}^H$. A selection method chooses, for each window, a subset $S\subseteq\{1,\dots,K\}$ of models to run and weights $\omega_k\geq 0$ with $\sum_{k\in S}\omega_k=1$. The final forecast is the weighted average of the forecasts of the models that ran:
\begin{equation}
\hat{\mathbf{y}}^{(q)}=\sum_{k\in S}\omega_k\,\hat{\mathbf{y}}^{(q)}_k,\qquad q\in\mathcal{Q}.
\end{equation}

The cost of a window is the time spent before and during forecasting,
\begin{equation}
\mathrm{cost}(\mathbf{x},S)=\tau_{\phi}+\tau_{g}+\sum_{k\in S}\tau_k ,
\end{equation}

where $\tau_\phi$ is the time of the characteristics, $\tau_g$ the time of the selector and $\tau_k$ the time of model $k$. The models differ in speed, but once the characteristics are made cheap (Section~\ref{sec:3.2}), each model costs far more than they do, so the cost is driven by which and how many models are in $S$. Methods that run all models before deciding have $|S|=K$, and some also run them on a past window. Our aim is to keep $|S|$ small while staying as accurate as these methods, and to fix $S$ before any model is run.

The method makes three choices on validation windows, once and in this order: first the selector's hyperparameters, with all $M$ characteristics (Section~\ref{sec:3.3}); then the characteristic set, by elimination with these hyperparameters and with provisional thresholds tuned on all $M$ characteristics (Section~\ref{sec:3.2}); and last the thresholds $T$ and $c$ for the chosen set (Section~\ref{sec:3.5}). Every one of these choices uses the same score. For a selection method, it is the geometric mean, over the $R$ configurations of the benchmark, of the method's MASE on configuration $r$ divided by the MASE of a fixed reference model on the same configuration. Here $\mathrm{MASE}_r$ is the mean of the per-window MASE values of configuration $r$, weighted by the number of observed points in each window:
\begin{equation}
V=\exp\Big(\frac{1}{R}\sum_{r=1}^{R}\log\frac{\mathrm{MASE}_r}{\mathrm{MASE}_r^{\mathrm{ref}}}\Big).
\end{equation}

MASE \cite{r43} is the mean absolute error of the median forecast, divided by the in-sample error of the seasonal naive forecast, as in GIFT-Eval. We use FlowState as the reference. Changing the reference multiplies $V$ by a constant, so it does not change any choice; lower is better.

\subsection{Characteristics and cost-aware elimination}\label{sec:3.2}

The selector can only be cheap if its inputs are cheap. Large libraries of time series characteristics exist, but computing a whole library can cost more than running a foundation model, which would defeat the purpose of deciding before running the models. We therefore start from a large library and let the data decide which characteristics are worth their time.

Each window is described by a vector $\boldsymbol{\phi}(\mathbf{x})\in\mathbb{R}^{D}$ computed on the last 4,096 points of its history. The full library holds $M$ characteristics, of which the elimination below keeps $D$: those of tsfeatures \cite{r32}, tsfresh \cite{r33} and catch22 \cite{r40}, the statistics used by TimeRouter \cite{r21}, landmarkers (the error of the naive, seasonal naive, mean and drift forecasts fitted on the history without its last $H$ points and scored on those points), and metadata (frequency, term, horizon, horizon over length, domain). Many characteristics share their computation, for example all those derived from one autocorrelation function. The categorical metadata (frequency, term, domain) are passed to XGBoost as categories. We split the characteristics into groups $u\in\mathcal{G}$ that are kept or removed together. Each group has a measured time $\tau_u$, its mean time per window on the validation set. Preparation steps that several groups share, such as filling missing values or computing the autocorrelation function, are timed separately and counted once, as long as any group that needs them is kept. These times differ by several orders of magnitude, and the full library can cost more per window than running a foundation model.

Elimination removes groups step by step, starting from $\mathcal{G}_0=\mathcal{G}$. At step $s$, the selector of Section~\ref{sec:3.3} is trained on the groups $\mathcal{G}_s$, and each group receives a score of importance per unit of time:
\begin{equation}
\rho_u=\frac{I_u}{\max(\tau_u,\,10^{-3}\,\mathrm{ms})},\qquad I_u=\sum_{j\in u}\mathrm{Gain}_j ,
\end{equation}

where $\mathrm{Gain}_j$ is the total gain of characteristic $j$ in the trained trees, that is, the summed loss reduction of all splits on it. The groups with the lowest scores are removed:
\begin{equation}
\mathcal{G}_{s+1}=\mathcal{G}_s\setminus\mathcal{E}_s,\qquad |\mathcal{E}_s|=\max\big(1,\ \mathrm{round}(0.1\,|\mathcal{G}_s\setminus\mathcal{G}_{\mathrm{meta}}|)\big),
\end{equation}

where $\mathcal{G}_{\mathrm{meta}}$ holds the metadata groups, which are always kept, and $\mathcal{E}_s$ holds the groups of $\mathcal{G}_s\setminus\mathcal{G}_{\mathrm{meta}}$ with the lowest $\rho_u$. Groups never used by the trees go first, and among equal scores the more expensive group goes first. Each step is scored on the validation windows with the full method, including the confidence rule of Section~\ref{sec:3.5} at fixed thresholds tuned once on the full library (same score, the $T$ grid of Section~\ref{sec:3.5} and $c\leq 0.20$), which are tuned again once the set is chosen. This traces the validation score $V(\mathcal{G}_s)$ against the characteristic time $\tau_\phi(\mathcal{G}_s)$, the sum of the times of the kept groups and of the preparation steps they need. We keep the step with the best validation score, $s^\star=\argmin_s V(\mathcal{G}_s)$. We had first planned to stop before the first step whose score gets worse; on this noisy curve that rule stopped before removing anything, so we switched to the best validation step after seeing the validation curve. Test scores were logged at every step for reporting, but they were not used in this choice.

Dividing the importance by the time makes the elimination remove first the groups that cost much and contribute little. Section~\ref{sec:5.3.2} compares the kept set with the full library.

\subsection{A probabilistic selector}\label{sec:3.3}

To decide before running the models, the selector must predict from the characteristics alone which model will do best on a window, and it must also say how sure it is, since the confidence rule acts on that number.

For each training window $i=1,\dots,N$, with characteristics $\boldsymbol{\phi}_i$, the label $\ell_i$ is the model with the lowest MASE on that window (ties go to the first model in pool order; windows where a model's MASE is not finite are left out):
\begin{equation}
\ell_i=\argmin_{k}\ \mathrm{MASE}\big(\hat{\mathbf{y}}^{(0.5)}_{k,i}\big).
\end{equation}

The selector $g$ is an XGBoost \cite{r36} classifier trained for $B$ boosting rounds. Each round adds one regression tree per model, and tree $h_{b,k}$ of round $b$ adds a score for model $k$. A softmax turns the summed scores into probabilities:
\begin{equation}
z_k(\boldsymbol{\phi})=z_k^{0}+\sum_{b=1}^{B}h_{b,k}(\boldsymbol{\phi}),\qquad p_k(\boldsymbol{\phi})=\frac{\exp z_k(\boldsymbol{\phi})}{\sum_{k'=1}^{K}\exp z_{k'}(\boldsymbol{\phi})}.
\end{equation}

The trees are fitted by minimizing the multi-class log loss plus the usual XGBoost L2 penalty on the leaf values:
\begin{equation}
\min_{\{h_{b,k}\}}\ -\sum_{i=1}^{N}\log p_{\ell_i}(\boldsymbol{\phi}_i)+\frac{\lambda}{2}\sum_{b=1}^{B}\sum_{k=1}^{K}\lVert\boldsymbol{\beta}_{b,k}\rVert^2,
\end{equation}

where $z_k^{0}$ is a constant starting score and $\boldsymbol{\beta}_{b,k}$ holds the leaf values of tree $h_{b,k}$. The hyperparameters (number of rounds $B$ from 50 to 500, depth from 2 to 10, learning rate from 0.005 to 0.3, row and column sampling from 0.5 to 1, minimum child weight from 1 to 100 and $\lambda$ from $10^{-3}$ to 10, the last three on a log scale) are chosen with Optuna \cite{r41} (seeded TPE sampler) in 100 trials, and the trial with the best score is kept. Each trial is scored by $V$ on the validation windows, with the model of highest probability as the forecast. The number of rounds is one of these hyperparameters, so no early-stopping holdout is needed on GIFT-Eval (the fev-bench fine-tuning of Section~\ref{sec:3.4} is the one exception). The search is run once on all characteristics, and its result is kept during the elimination.

The output we use is the whole probability vector $\mathbf{p}=(p_1,\dots,p_K)$, not only its largest entry. The log loss rewards probabilities that match how often each model actually wins, which is why the confidence rule can read $p_k$ as a measure of confidence. Whether this holds in practice is an empirical question; Section~\ref{sec:5.3.3} checks it on the test windows.

\subsection{Training windows: benchmark history or synthetic series}\label{sec:3.4}

Each label needs the forecasts of all $K$ models on a window whose future is known. Running the models once on such windows is a large part of the training cost, and it is also what ties a selector to the data it was trained on. We use two sources of labeled windows.

\textbf{Benchmark history.} For each series we cut one training window of length $H$ just before the validation window, run the four models on it once, and compute the characteristics on the history before it. This gives one labeled window per series. On fev-bench the selector keeps the GIFT-Eval settings and characteristics; it is trained on the second past window of Section~\ref{sec:4.1}, and the third, just before the test, sets the number of rounds by early stopping (at most 2,000, patience 50) and then the thresholds $T$ and $c$ (grid with $c\leq 0.20$, ties going to fewer models). The validation window is used only for the choices above, and the test windows are scored once.

\textbf{Synthetic series.} The second source does not need the history of the target benchmark. We generate series with a component model, run the four models on their last $H$ points, and train on the resulting labels. A synthetic series has $n=L+H$ points, indexed by $t=0,\dots,n-1$; its first $L$ points play the role of the history $\mathbf{x}$ and the last $H$ points the role of the future. Before rescaling, the series is
\begin{equation}
\begin{aligned}v_t={}&a_1\,\tfrac{t}{n}+a_2\,\big(\tfrac{t}{n}-t_{\mathrm{cp}}\big)_+ +A_1\sin\Big(\frac{2\pi t}{P_1}+\psi_1\Big)+A_2\sin\Big(\frac{2\pi t}{P_2}+\psi_2\Big)\\&+\sigma e_t+\chi\,\mathrm{gp}_t+\sigma\,\zeta_t\,\mathbf{1}[o_t<\pi_{\mathrm{sp}}]+\sum_{m=1}^{J}\delta_m\,\mathbf{1}\big[\tfrac{t}{n}\geq\eta_m\big] .\end{aligned}
\end{equation}

The terms are, in order, a trend whose slope changes at $t_{\mathrm{cp}}\sim\mathcal{U}(0.3,0.9)$; two seasonal cycles with random phases $\psi_1,\psi_2$ and periods $P_1,P_2$ set by the frequency (24 and 168 for hourly data, 7 and 365 for daily data, 52 for weekly, 12 for monthly and 4 for quarterly data, none for yearly data, and the season length and seven times it for minute and second data and for hourly data whose season length is not 24; a missing period drops its term); a noise term $e_t$; a Gaussian-process sample $\mathrm{gp}_t$; spikes, which occur where $o_t\sim\mathcal{U}(0,1)$ falls below the rate $\pi_{\mathrm{sp}}$ and have size $\sigma\zeta_t$ with $\zeta_t\sim\mathcal{N}(0,5^2)$; and $J\in\{0,1,2,3\}$ level shifts of size $\delta_m\sim\mathcal{N}(0,1)$ at times $\eta_m\sim\mathcal{U}(0,1)$. The noise mixes an AR(1) process and a random walk driven by the same innovations $\varepsilon_t\sim\mathcal{N}(0,1)$:
\begin{equation}
e_t=(1-\kappa)\,\tilde{e}_t+\frac{\kappa}{\sqrt{n}}\sum_{t'\leq t}\varepsilon_{t'},\qquad \tilde{e}_t=\alpha\,\tilde{e}_{t-1}+\varepsilon_t ,
\end{equation}

with $\tilde{e}$ rescaled to unit variance. The Gaussian-process term follows KernelSynth \cite{r11}: a random sum or product of up to four kernels (periodic, RBF, rational quadratic, linear, white noise), sampled on at most 512 points, interpolated to $n$ points and standardized. The series is then standardized and moved to a level $\mu$ and a spread $\sigma_y$: $x_t=\mu+\sigma_y\,(v_t-\bar{v})/\mathrm{sd}(v)$. If $\pi_0>0.02$ the series is intermittent: each value is set to zero with probability $\pi_0$, and the others are replaced by their absolute value. Finally a share $\nu$ of the history values is removed to mimic missing data.

The shape of a series is controlled by eleven parameters, $\boldsymbol{\theta}=(a_1,a_2,A_1,A_2,\alpha,\kappa,\sigma,\pi_{\mathrm{sp}},J,\pi_0,\chi)$, which lie in the box $\Theta=[-3,3]^2\times[0,3]^2\times[-0.9,0.99]\times[0,1]\times[0.05,2]\times[0,0.05]\times[0,3]\times[0,0.95]\times[0,2]$, with $J$ rounded to an integer. In the main variant they are drawn without looking at any benchmark series:
\begin{equation}
\begin{aligned}&\boldsymbol{\theta}\sim\mathcal{U}(\Theta),\qquad \sigma_y=10^{\xi_1},\ \xi_1\sim\mathcal{U}(-1,3),\qquad \mu=\sigma_y\,\xi_2,\ \xi_2\sim\mathcal{U}(-1,5),\\&L=\mathrm{round}\big(10^{\xi_3}\big),\qquad \xi_3\sim\mathcal{U}\big(\log_{10}\max(3H,100),\ \log_{10}4096\big).\end{aligned}
\end{equation}

The frequency and the term (short, medium, long) are drawn uniformly from the frequency and term combinations of the benchmark, and $H$ follows from them by the GIFT-Eval rule. Eighty percent of the series have no missing values; for the others $\nu\sim\mathcal{U}(0,0.2)$. In a second variant, used for comparison in Section~\ref{sec:5.3.8}, the parameters are fitted so that the series matches a target characteristic vector $\boldsymbol{\phi}^{\ast}$ taken from a benchmark validation window, in the spirit of GRATIS \cite{r38}:
\begin{equation}
\boldsymbol{\theta}^{\ast}=\argmin_{\boldsymbol{\theta}\in\Theta}\ \frac{1}{|\mathcal{C}|}\sum_{j\in\mathcal{C}}\Big|F_j\big(\phi_j(\mathbf{x}_{\boldsymbol{\theta}})\big)-F_j\big(\phi^{\ast}_j\big)\Big| ,
\end{equation}

where $\mathbf{x}_{\boldsymbol{\theta}}$ is the history of the series generated with $\boldsymbol{\theta}$, $\mathcal{C}$ holds the numerical characteristics that are not set directly (length, horizon and horizon over length are) and are finite for the target, and $F_j$ is the empirical distribution function of characteristic $j$ over the benchmark's validation windows, with every configuration weighted equally. Comparing positions in $F_j$ rather than raw values puts characteristics with very different scales on the same footing. $F_j$ is read from 201 quantiles, a tied value takes the middle of its block, and a candidate characteristic that is not finite counts as 0.5. Here the level, spread, missing share and length are copied from the target, and the search uses differential evolution (population 64, five generations, 320 evaluations per series).

For both variants, the characteristics are computed on the first $L$ points with the same code as for the benchmark, and the label is the model with the lowest MASE on the last $H$ points. A synthetic series has no domain label, so this selector uses the kept characteristics except the domain. Its hyperparameters and thresholds are chosen with the same searches as above, on the synthetic series of a few frequency and term combinations held out from training (Section~\ref{sec:4.5}). This selector still uses a characteristic set chosen on GIFT-Eval validation windows. In the fully clean variant, the elimination of Section~\ref{sec:3.2} is also run on synthetic series only, and no benchmark window is used before the test. Sections~\ref{sec:5.1} and \ref{sec:5.3.2} report what this costs in accuracy, and Section~\ref{sec:5.3.6} also how it varies with the number of synthetic series.

\subsection{The confidence rule and the blend}\label{sec:3.5}

Running only the top model is cheapest, but the selector is often unsure, and then a wrong pick is expensive. Blending all $K$ models is safer, but it pays for models the selector already considers unlikely to help. The confidence rule takes the middle path, window by window.

Let $k^\star=\argmax_k p_k$ be the top model and $p_{k^\star}$ its probability. Two thresholds, $T$ and $c$, decide which models run:
\begin{equation}
S(\mathbf{p})=\begin{cases}\{k^\star\} & \text{if } p_{k^\star}\geq T,\\ \{k:\ p_k\geq c\}\cup\{k^\star\} & \text{otherwise.}\end{cases}
\end{equation}

When the selector is confident, only its top model runs. When it is not, every model it still finds plausible runs, and the others are never called. The models that ran are blended with their probabilities, rescaled to sum to one over $S$:
\begin{equation}
\omega_k=\frac{p_k}{\sum_{k'\in S}p_{k'}},\qquad k\in S ,
\end{equation}

and the same weights are applied to every quantile level in the forecast of Section~\ref{sec:3.1}. If a model in a blend returns a forecast that is not finite, its weight is set to zero and the others are rescaled. The average number of models run over a set $\mathcal{I}$ of windows is
\begin{equation}
\bar{n}(T,c)=\frac{1}{|\mathcal{I}|}\sum_{i\in\mathcal{I}}\big|S(\mathbf{p}_i)\big| .
\end{equation}

The two thresholds are set by a grid search on the validation windows, once the characteristic set is fixed, over $T\in\{0.30,0.31,\dots,0.95\}$ and $c\in\{0,0.02,0.05,0.08,0.10,0.12,0.15,0.20,0.25,0.30,0.35,0.40\}$, keeping the pair with the best validation score, $(T^\star,c^\star)=\argmin_{T,c}V(T,c)$. Algorithm 1 summarizes the procedure for one window.

\begin{center}
\fbox{\begin{minipage}{0.96\textwidth}
\setlength{\parskip}{2pt}
\textbf{Algorithm 1.} Forecasting one window.

\textbf{Input:} history $\mathbf{x}$, horizon $H$, selector $g$, thresholds $T$ and $c$, pool $f_1,\dots,f_K$.

1: $\boldsymbol{\phi}\leftarrow$ the $D$ kept characteristics: metadata, and statistics of the last 4,096 points of $\mathbf{x}$

2: $\mathbf{p}\leftarrow g(\boldsymbol{\phi})$, one probability per model

3: $k^\star\leftarrow\argmax_k p_k$

4: \textbf{if} $p_{k^\star}\geq T$ \textbf{then} $S\leftarrow\{k^\star\}$ \textbf{else} $S\leftarrow\{k: p_k\geq c\}\cup\{k^\star\}$

5: \textbf{for} $k\in S$: run $f_k$ on $\mathbf{x}$ to get $\hat{\mathbf{y}}^{(q)}_k$ for every $q\in\mathcal{Q}$; models outside $S$ are never run

6: $\omega_k\leftarrow p_k/\sum_{k'\in S}p_{k'}$ for $k\in S$

7: \textbf{return} $\hat{\mathbf{y}}^{(q)}=\sum_{k\in S}\omega_k\,\hat{\mathbf{y}}^{(q)}_k$ for every $q\in\mathcal{Q}$
\end{minipage}}
\end{center}

The rule contains the two simple strategies as special cases: $T=0$ always runs the top model alone, and $T>1$ with $c=0$ always runs all $K$ models with probability weights. Between them, the number of models adapts to each window. Section~\ref{sec:5.3.1} compares the rule with both.

\section{Experimental Setup}\label{sec:4}

\subsection{Benchmarks and splits}\label{sec:4.1}

\textbf{GIFT-Eval} \cite{r19} has 97 configurations, built from 55 dataset and frequency setups and three prediction lengths (short, medium, long). The test set is the last $w$ windows of horizon $H$ of each series, where $w$ depends on the series length as defined by the benchmark. The validation set is the window of length $H$ just before the test set, and our training window is the window of length $H$ before that. Baselines that need three past windows get an additional past window before the training window.

\textbf{fev-bench} \cite{r20} has 100 tasks. We run all of them, and for every method, multivariate series are treated as separate univariate series and covariates are ignored. For the three largest tasks (M5 at daily, weekly and monthly frequency), we use a random sample of 5,000 series each, drawn with seed 0. Three past windows are cut from the history just before the first test window. CATS is trained on the second (the training window) and tuned on the third, the validation window just before the test. The first is used only by the baselines that need three past windows. The test windows are scored once. Twenty-two tasks share their data source with GIFT-Eval; we checked that this overlap is not what drives the results.

\subsection{Candidate models}\label{sec:4.2}

To keep the comparison as direct as possible, we use the same four candidate models as TimeRouter: Chronos-2 \cite{r14}, PatchTST-FM \cite{r17} (a patch-based transformer in the line of PatchTST \cite{r42}), Sundial \cite{r15} and FlowState \cite{r16}. All of them run zero-shot and output nine quantile levels (0.1 to 0.9). Their forecasts are computed once and stored, so every selection method works from identical forecasts.

\subsection{Baselines}\label{sec:4.3}

\textbf{Same models, our runs.} TimeRouter is run from its released code and weights, trained on the GIFT-Eval training split, on our forecasts. TSOrchestra is run from its released code without the language model, with batches that never mix windows of the same series; the released batching mixes several test windows and leaks future values. It runs the four models on the window just before the one to predict and fits its weights there, again for every window. FairAMO (argmin) picks, for each dataset, the model with the lowest error on three past windows (the original paper uses eleven windows and a pool of five models). We also report the median and the equal average of the four models, each single model, and the oracle that picks the best model for every window.

\textbf{As reported.} For TSOrchestra, MoiraiAgent, ZooCast, Synapse and TimeCopilot we quote the public GIFT-Eval leaderboard. These methods use other model pools, so they are not directly comparable, and none of them reports fev-bench results.

\subsection{Metrics, cost and significance}\label{sec:4.4}

Accuracy is measured with MASE \cite{r43} and CRPS \cite{r44}; as in GIFT-Eval, CRPS is approximated by the weighted quantile loss on nine levels. Both are reported as a ratio to seasonal naive and aggregated by the geometric mean over configurations (GIFT-Eval) or tasks (fev-bench). Lower is better.

Cost is counted in model runs per window, written as past + test. TimeRouter, for example, costs 4 + 4: it runs the four models on a past window and again on the forecast window. Times are averaged over all test windows. When a past window is itself a test window that was already forecast, its forecasts are reused and not paid for again. Times in milliseconds come from one timing table of the four models, plus the selector's own time (characteristics and prediction) on one CPU core.

Significance comes from a paired bootstrap \cite{r45} that resamples whole configurations or tasks, with 1,000 resamples, a 95\% interval and a fixed seed. The statistic is the difference in geometric-mean score to seasonal naive. A method is better if the interval lies below zero, worse if it lies above, and tied if it contains zero. Three caveats apply: a tie is not a proof of equivalence, there is no correction for multiple comparisons, and the configurations of one dataset are treated as independent.

\subsection{Implementation}\label{sec:4.5}

The selector and the characteristics run on one CPU core. The foundation models run once, on a GPU, and all methods share their stored outputs. Every random seed is fixed, and the test windows are never used to choose hyperparameters, characteristics or thresholds. The characteristic library holds $M = 885$ characteristics in 168 groups. On GIFT-Eval, the chosen hyperparameter trial has 266 boosting rounds, depth 10 and a learning rate of 0.006. CATS-Syn is trained on 30,000 generated series; its hyperparameters and thresholds are chosen on the synthetic series of 3 of the 17 frequency and term combinations, held out from training. The size of 30,000 series was not tuned: we first ran CATS-Syn at eight sizes, from 1,000 to 60,000 series, and report the size with the best GIFT-Eval test score (Section~\ref{sec:5.3.8}). The other sizes of Section~\ref{sec:5.3.6} were run later and did not change this choice. On the held-out synthetic series, the sizes from 30,000 to 60,000 score within 0.002 of each other and 30,000 is not the best of them, so the CATS-Syn row of Table~\ref{tab:1} is slightly optimistic.

\section{Results}\label{sec:5}

This section investigates whether a selector that decides before running any foundation model can match the methods that run all of them, and at what cost. We first compare the accuracy of the forecasts with that of the foundation models and of the other selection methods on both benchmarks (Section~\ref{sec:5.1}). We then measure efficiency (Section~\ref{sec:5.2}), first at inference and then in training. Section~\ref{sec:5.3} examines each part of the method separately through ablation studies.

\subsection{Forecasting effectiveness}\label{sec:5.1}

Table~\ref{tab:1} reports the results on both benchmarks. It lists the foundation models run alone, then the selection methods, then our selector, CATS. CATS learns from past windows of the benchmark it is tested on. CATS-Syn is the same selector trained on synthetic series only. The oracle picks, for each window, the candidate model with the lowest error once the true values are known. It cannot be used in practice, but it shows how much there is to gain from choosing a model for each window.

\textbf{GIFT-Eval.} CATS has the lowest MASE of all methods (0.6752) and, together with CATS-Syn, the lowest CRPS (0.4667). It runs 2.3 of the four models per window on average and none on a past window, while TimeRouter and TSOrchestra (released code) run all four models twice. Only FairAMO and ZooCast, which always run a single model, need fewer forecast runs. Against TimeRouter, TSOrchestra (released code) and FairAMO, the gain in CRPS is statistically significant, but the gain in MASE is not. Selecting per window also pays off against always using the same model: MASE falls from 0.7015 for FlowState, the best foundation model on this metric, to 0.6752, which closes about a quarter of the gap to the oracle. FairAMO shows the limit of keeping one model per dataset. Its MASE is close to that of the other selection methods, but its CRPS (0.4929) is worse than that of FlowState alone (0.4866). Among the methods with other candidate models, TSOrchestra (leaderboard) comes closest to CATS, with 0.6768 and 0.4680.

\begin{table}[!htbp]
\centering
\caption{Results on GIFT-Eval (97 configurations) and fev-bench (100 tasks). MASE and CRPS are relative to seasonal naive; lower is better. The best value of each column is in \textbf{bold}, the second best is \second{underlined} and the third best has a \third{dashed underline}; the oracle is not ranked. Forecast runs are ranked among the selection methods only (fewest is best). Methods with other candidate models have no published fev-bench result.}
\label{tab:1}
\tablefont
\begin{tabular}{lcccc@{\hspace{4pt}}c@{\hspace{4pt}}cccc}
\toprule
 & \multicolumn{4}{c}{\textbf{GIFT-Eval}} &  & \multicolumn{4}{c}{\textbf{fev-bench}} \\
\cmidrule(lr){2-5}\cmidrule(lr){7-10}
 & \multicolumn{2}{c}{Model runs} &  &  &  & \multicolumn{2}{c}{Model runs} &  &  \\
\cmidrule(lr){2-3}\cmidrule(lr){7-8}
Method & Past & Forecast & MASE & CRPS &  & Past & Forecast & MASE & CRPS \\
\midrule
\rowcolor[HTML]{EDEDED} \multicolumn{10}{l}{\textit{Foundation models}} \\
\hspace*{0.6em}Sundial & 0 & 1 & 0.7496 & 0.5598 &  & 0 & 1 & 0.7326 & 0.6082 \\
\hspace*{0.6em}PatchTST-FM & 0 & 1 & 0.7072 & 0.4830 &  & 0 & 1 & 0.6592 & 0.5127 \\
\hspace*{0.6em}Chronos-2 & 0 & 1 & 0.7032 & 0.4937 &  & 0 & 1 & 0.6718 & 0.5174 \\
\hspace*{0.6em}FlowState & 0 & 1 & 0.7015 & 0.4866 &  & 0 & 1 & 0.6831 & 0.5233 \\
\hspace*{0.6em}Oracle (best model per window) & -- & -- & 0.5987 & 0.4271 &  & -- & -- & 0.5299 & 0.4203 \\
\midrule
\rowcolor[HTML]{EDEDED} \multicolumn{10}{l}{\textit{Selection methods, same candidate models as ours (run by us)}} \\
\hspace*{0.6em}Equal average & 0 & 4 & 0.6893 & 0.4772 &  & 0 & 4 & 0.6527 & 0.5047 \\
\hspace*{0.6em}Median & 0 & 4 & 0.6863 & \third{0.4706} &  & 0 & 4 & 0.6486 & 0.5013 \\
\hspace*{0.6em}FairAMO (argmin)* & once & \textbf{1} & 0.6856 & 0.4929 &  & once & \textbf{1} & \third{0.6275} & \third{0.4899} \\
\hspace*{0.6em}TSOrchestra (released code)\textsuperscript{\textdagger} & 4 & 4 & 0.6813 & 0.4787 &  & 4 & 4 & \second{0.6227} & \textbf{0.4871} \\
\hspace*{0.6em}TimeRouter & 4 & 4 & \third{0.6770} & 0.4720 &  & 4 & 4 & 0.6391 & 0.4984 \\
\midrule
\rowcolor[HTML]{EDEDED} \multicolumn{10}{l}{\textit{Selection methods, other candidate models (published leaderboard scores)}} \\
\hspace*{0.6em}TimeCopilot & 0 & 3 & 0.7051 & 0.4831 &  & \multicolumn{4}{c}{\multirow{5}{*}{\textit{not reported}}} \\
\hspace*{0.6em}Synapse & 6\textsuperscript{\textdaggerdbl} & 6 & 0.6986 & 0.4794 &  & \multicolumn{4}{c}{} \\
\hspace*{0.6em}ZooCast & 0 & \textbf{1} & 0.6922 & 0.4822 &  & \multicolumn{4}{c}{} \\
\hspace*{0.6em}MoiraiAgent & 3 & 3\textsuperscript{\S} & 0.6887 & 0.4756 &  & \multicolumn{4}{c}{} \\
\hspace*{0.6em}TSOrchestra (leaderboard)\textsuperscript{\textdagger} & $\geq$4 & 4 & \second{0.6768} & \second{0.4680} &  & \multicolumn{4}{c}{} \\
\midrule
\rowcolor[HTML]{EDEDED} \multicolumn{10}{l}{\textit{Proposed method}} \\
\rowcolor[HTML]{EAF1FA} \hspace*{0.6em}CATS-Syn & 0 & \third{2.48} & 0.6840 & \textbf{0.4667} &  & 0 & \second{2.86} & 0.6476 & 0.4989 \\
\rowcolor[HTML]{EAF1FA} \hspace*{0.6em}CATS & 0 & \second{2.32} & \textbf{0.6752} & \textbf{0.4667} &  & 0 & \third{2.94} & \textbf{0.6216} & \second{0.4872} \\
\bottomrule
\end{tabular}

\vspace{4pt}
\begin{minipage}{\textwidth}\notefont Model runs are counted for each window to predict. \textbf{Past}: models run on earlier windows, to compare the candidates before choosing. \textbf{Forecast}: models run on the window to predict. Runs used for training are not included (Table~\ref{tab:3}). CATS and CATS-Syn use characteristics chosen on GIFT-Eval validation windows, and CATS-Syn is trained on 30,000 series. *The model is chosen once per dataset or task from the errors of all four models on three past windows. On GIFT-Eval, one, two and three windows give a MASE of 0.6808, 0.6813 and 0.6856. \textsuperscript{\textdagger}Released code: our run without the language model, with batches that never mix windows. With its original batching, which leaks future values, it scores 0.663 / 0.463 on GIFT-Eval; the leaderboard score may include this effect (not proven). The number of past windows behind the leaderboard score is not stated. \textsuperscript{\textdaggerdbl}Assumed, not stated in the paper. \textsuperscript{\S}Plus one language model call.\end{minipage}
\end{table}

\textbf{fev-bench.} CATS has the lowest MASE (0.6216), ahead of TSOrchestra (released code) with 0.6227 and FairAMO with 0.6275. In CRPS, it is practically equal to TSOrchestra (0.4872 and 0.4871), which has the lowest value. The differences with these two methods are not significant, but CATS reaches this accuracy with 2.9 model runs per window, where TSOrchestra needs eight. Compared with TimeRouter, it is significantly better in MASE, while its gain in CRPS is not significant; on the 78 tasks that share no data source with GIFT-Eval it is significantly better on both metrics. CATS runs more models here than on GIFT-Eval (2.9 against 2.3), mainly because it is less certain on a few large tasks, such as favorita\_stores and rossmann.

\textbf{Accuracy against cost.} Taken together, the two benchmarks show that CATS is a good compromise between accuracy and cost. CATS has the lowest MASE on both benchmarks, the lowest CRPS on GIFT-Eval, and a CRPS within 0.0001 of the lowest on fev-bench. Among the methods tested on both benchmarks, only FairAMO runs fewer models, and it pays for this in accuracy. On GIFT-Eval, going from one model run to 2.3 with CATS lowers CRPS by 5.3\%, a significant gain, and MASE by 1.5\%. On fev-bench, CATS is also ahead on both metrics, by less than 1\%, which is not significant. TimeRouter and TSOrchestra (released code), the closest methods in accuracy, run eight models per window. CATS runs 71\% fewer on GIFT-Eval and 63\% fewer on fev-bench, and still 42\% and 27\% fewer if they reuse their forecasts of the previous window. Despite this lower cost, it is not significantly worse than either of them on any metric, and it is significantly better than both in CRPS on GIFT-Eval and than TimeRouter in MASE on fev-bench. It therefore matches or improves on the accuracy of the methods that run every model, with far fewer model runs.

\textbf{Training on synthetic series.} CATS-Syn shows that a useful selector can be built without training on the target data. It is trained on synthetic series only, with no forecast on any real series, and it still has a lower MASE and CRPS than each of the four candidate models on both benchmarks. On GIFT-Eval, it reaches 0.6840 and 0.4667, against 0.7015 for the best single model in MASE (FlowState) and 0.4830 for the best in CRPS (PatchTST-FM), and the gain over each of the four models is significant on both metrics. On fev-bench, it reaches 0.6476 and 0.4989, against 0.6592 and 0.5127 for PatchTST-FM, the best single model on both metrics; the gain there is significant against the other three models, but not against PatchTST-FM. The best single model also changes from one benchmark to the other, and is not known in advance. The selector avoids this choice: it can be applied directly to a new dataset, without collecting past forecasts or training on it. It is not the best selection method, since training on the benchmark still helps, mostly on fev-bench, where TSOrchestra (released code) is also significantly better in MASE. It does not, however, differ significantly from TimeRouter on either benchmark. If the characteristics are chosen on synthetic series as well, so that no benchmark data is used at any step, MASE is 0.6887 on GIFT-Eval, still below every single model, and 0.6598 on fev-bench, level with PatchTST-FM; both are significantly worse than TimeRouter (Section~\ref{sec:5.3.2}).

\subsection{Forecasting efficiency}\label{sec:5.2}

A selection method has two costs. The first is paid at every forecast: the time to choose the models and run them (Section~\ref{sec:5.2.1}). The second is paid before the first forecast: the training windows and the time needed to prepare the method (Section~\ref{sec:5.2.2}).

\subsubsection{Inference time}\label{sec:5.2.1}

Table~\ref{tab:2} gives the average time each method needs to forecast one test window, split into the time to compute the characteristics, the time to select the models and the time to run them. CATS takes 86.45 ms on GIFT-Eval and 116.84 ms on fev-bench. CATS-Syn is even faster, with 76.83 ms and 99.44 ms. On GIFT-Eval it runs slightly more models than CATS (2.48 against 2.32), but it runs Sundial, the slowest of the four, in only 9\% of the windows, against 31\% for CATS. TimeRouter needs 254.68 ms and 231.51 ms, because it runs all four models on every test window, and also on one earlier window per series to compare them. CATS therefore takes 66\% less time than TimeRouter on GIFT-Eval and 50\% less on fev-bench, and CATS-Syn 70\% and 57\% less.

\begin{table}[!htbp]
\centering
\caption{Average forecasting time per test window, in milliseconds, with the same four candidate models. Lower is better. Selection methods are ranked by total time: the fastest is in \textbf{bold}, the second fastest is \second{underlined} and the third fastest has a \third{dashed underline}.}
\label{tab:2}
\tablefont
\begin{tabular}{lcccc@{\hspace{4pt}}c@{\hspace{4pt}}cccc}
\toprule
 & \multicolumn{4}{c}{\textbf{GIFT-Eval}} &  & \multicolumn{4}{c}{\textbf{fev-bench}} \\
\cmidrule(lr){2-5}\cmidrule(lr){7-10}
Method & Characteristics & Selection & Inference & Total &  & Characteristics & Selection & Inference & Total \\
\midrule
\rowcolor[HTML]{EDEDED} \multicolumn{10}{l}{\textit{Foundation models}} \\
\hspace*{0.6em}Sundial & -- & -- & 91.40 & 91.40 &  & -- & -- & 81.40 & 81.40 \\
\hspace*{0.6em}PatchTST-FM & -- & -- & 22.23 & 22.23 &  & -- & -- & 19.62 & 19.62 \\
\hspace*{0.6em}Chronos-2 & -- & -- & 26.04 & 26.04 &  & -- & -- & 22.90 & 22.90 \\
\hspace*{0.6em}FlowState & -- & -- & 36.65 & 36.65 &  & -- & -- & 57.62 & 57.62 \\
\midrule
\rowcolor[HTML]{EDEDED} \multicolumn{10}{l}{\textit{Selection methods, same candidate models as ours (run by us)}} \\
\hspace*{0.6em}Equal average & -- & -- & 176.31 & 176.31 &  & -- & -- & 181.54 & 181.54 \\
\hspace*{0.6em}Median & -- & -- & 176.31 & 176.31 &  & -- & -- & 181.54 & 181.54 \\
\hspace*{0.6em}FairAMO (argmin)* & -- & -- & 30.32 & \textbf{30.32} &  & -- & -- & 40.29 & \textbf{40.29} \\
\hspace*{0.6em}TSOrchestra (released code) & -- & 0.06 & 251.99 & 252.05 &  & -- & 0.08 & 229.20 & 229.28 \\
\hspace*{0.6em}TimeRouter & 2.54 & 0.15 & 251.99 & 254.68 &  & 2.10 & 0.21 & 229.20 & 231.51 \\
\midrule
\rowcolor[HTML]{EDEDED} \multicolumn{10}{l}{\textit{Proposed method}} \\
\rowcolor[HTML]{EAF1FA} \hspace*{0.6em}CATS-Syn & 0.51 & 0.01 & 76.31 & \second{76.83} &  & 0.62 & 0.03 & 98.79 & \second{99.44} \\
\rowcolor[HTML]{EAF1FA} \hspace*{0.6em}CATS & 0.51 & 0.04 & 85.90 & \third{86.45} &  & 0.62 & 0.13 & 116.09 & \third{116.84} \\
\bottomrule
\end{tabular}

\vspace{4pt}
\begin{minipage}{\textwidth}\notefont All times are averaged over all test windows. \textbf{Characteristics}: the inputs of the selector, computed from the past of the series (38 characteristics for CATS, 37 for CATS-Syn, its own features for TimeRouter). \textbf{Selection}: the step that chooses or weights the models (XGBoost prediction for CATS and CATS-Syn, router for TimeRouter, weight fitting for TSOrchestra). Both are computed on one CPU core, and a dash means that the method does not have this step for each window. \textbf{Inference}: the time of the foundation models that are run. TimeRouter and TSOrchestra (released code) also need the forecasts of all four models on the window just before the one they predict. For the first test window of a series, these forecasts must be computed and their time is included; for the later test windows, we reuse the forecasts that already exist. The released code of TSOrchestra does not reuse them and runs all four models twice for every window, which would take 352.7 ms and 362.9 ms. Our run of TSOrchestra does not include its language model. \textbf{Total}: the sum of the three. On GIFT-Eval, the time per window of each foundation model and of the characteristics was measured on earlier windows of the same series. *Its choice is made once per dataset, and the runs on past windows that it needs beforehand are counted in Table~\ref{tab:3}. If the choice is updated at every window, all four models must be run (176.3 ms and 181.5 ms).\end{minipage}
\end{table}

The characteristics and the selection cost almost nothing. After elimination, CATS and CATS-Syn need 0.51 ms per window on GIFT-Eval and 0.62 ms on fev-bench to compute the characteristics, against 2.54 ms and 2.10 ms for the features of TimeRouter. The selection adds at most 0.13 ms. Together, the two steps take less than 1\% of the total time of CATS and CATS-Syn. The time is therefore set by the models that are run, and running fewer of them is what saves time. On GIFT-Eval, both are even faster than running Sundial alone (91.4 ms), although they run 2.3 and 2.5 models on average.

\textbf{Accuracy against time.} FairAMO is the fastest selection method, because it always runs a single model, and CATS-Syn and CATS come next. This speed has a cost in accuracy: as shown in Section~\ref{sec:5.1} (Table~\ref{tab:1}), CATS has a lower error than FairAMO on both benchmarks and on both metrics. On GIFT-Eval, its CRPS is 5.3\% lower, which is significant, and its MASE 1.5\% lower. On fev-bench, the gains are below 1\% and not significant. FairAMO also needs three past windows of each new dataset before its first forecast (Section~\ref{sec:5.2.2}). At the other end, TimeRouter and TSOrchestra (released code) run every model and take about three times as long as CATS on GIFT-Eval and twice as long on fev-bench, without being significantly more accurate on any metric. CATS is thus an efficient method with very good accuracy: it has the lowest MASE on both benchmarks, at a third to a half of the time of the methods closest to it. CATS-Syn is faster still and needs no target data for training. It is also more accurate than FairAMO on GIFT-Eval, but less accurate on fev-bench (MASE of 0.6476 against 0.6275).

\subsubsection{Training cost}\label{sec:5.2.2}

\begin{table}[!htbp]
\centering
\caption{What each method needs before its first forecast on a benchmark, with the same four candidate models. Training windows: number of windows, from past data or synthetic series, that the four models must forecast before testing, so that the method can train, tune or choose. Foundation models: GPU hours to run the four models on these windows. Selection method: CPU hours to build and train the selector, fit the weights or choose the model. Lower is better, and the lowest value is in bold.}
\label{tab:3}
\tablefont
\begin{tabular}{lC{1.78cm}C{1.78cm}C{1.78cm}@{\hspace{4pt}}c@{\hspace{4pt}}C{1.78cm}C{1.78cm}C{1.78cm}}
\toprule
 & \multicolumn{3}{c}{\textbf{GIFT-Eval}} &  & \multicolumn{3}{c}{\textbf{fev-bench}} \\
\cmidrule(lr){2-4}\cmidrule(lr){6-8}
Method & Training windows & Foundation models (GPU~hours) & Selection method (CPU~hours) &  & Training windows & Foundation models (GPU~hours) & Selection method (CPU~hours) \\
\midrule
\rowcolor[HTML]{EDEDED} \multicolumn{8}{l}{\textit{Selection methods, same candidate models as ours}} \\
\hspace*{0.6em}FairAMO (argmin) & 473,280 & 23.1* & \textbf{\textless{}0.1} &  & 144,070 & 6.1 & \textless{}0.1 \\
\hspace*{0.6em}TSOrchestra (released code) & 159,376 & 8.0*\textsuperscript{\textdagger} & \textbf{\textless{}0.1} &  & 51,604 & 2.2\textsuperscript{\textdagger} & \textless{}0.1 \\
\hspace*{0.6em}TimeRouter & 310,000\textsuperscript{\textdaggerdbl} & 15.2\textsuperscript{\textdaggerdbl} & 0.3\textsuperscript{\textdaggerdbl} &  & \textbf{0} & \textbf{0} & \textbf{0} \\
\midrule
\rowcolor[HTML]{EDEDED} \multicolumn{8}{l}{\textit{Proposed method}} \\
\rowcolor[HTML]{EAF1FA} \hspace*{0.6em}CATS-Syn & \textbf{29,997} & \textbf{1.6} & 0.6 &  & \textbf{0} & \textbf{0} & \textbf{0} \\
\rowcolor[HTML]{EAF1FA} \hspace*{0.6em}CATS & 318,744 & 15.9* & 24.5\textsuperscript{\S} &  & 102,276 & 4.3 & 0.3 \\
\bottomrule
\end{tabular}

\vspace{4pt}
\begin{minipage}{\textwidth}\notefont *The GPU time of the validation window was not recorded; we estimate it at 8.0 hours from the window before it. \textsuperscript{\textdagger}The weights are fitted on the window just before the forecast and fitted again for every window; the time at forecast is in Table~\ref{tab:2}. The released code also runs the models again on that window each time, which would take 18.2 hours on GIFT-Eval and 8.0 hours on fev-bench. The full method of the paper also fine-tunes a language model, which is not counted here. \textsuperscript{\textdaggerdbl}Our estimate. Its paper gives about 155,000 training rows, and each row needs the forecasts of the four models on two windows; we multiply them by our own inference times (176.3 ms for the four models). This is a lower bound, because these rows are what remains after some windows were forecast and then left out. Its selection method time adds our time for its features, the 110 seconds of training given in its paper and the five-fold search of its thresholds. \textsuperscript{\S}Spent almost entirely once: 6.7 hours to compute all 885 characteristics, 14.5 hours to tune the hyperparameters and 3.3 hours to eliminate characteristics. Training the final selector takes 87 seconds. TimeRouter and CATS-Syn are trained once and used on both benchmarks. CATS-Syn is trained on 30,000 synthetic series; it reuses the characteristics chosen for CATS.\end{minipage}
\end{table}

Table~\ref{tab:3} gives the cost of preparing each method. It has two parts. The first is the time to run the four foundation models on past windows, on a GPU. The second is the time to train the selection method itself, on a CPU. CATS uses two past windows per series, one to train the selector and one to tune it. FairAMO trains nothing, but it needs three past windows to choose its model. CATS therefore needs 31\% less foundation model time than FairAMO on GIFT-Eval (15.9 against 23.1 hours) and 29\% less on fev-bench (4.3 against 6.1 hours). With the eleven windows of its paper, FairAMO would need about 85 hours on GIFT-Eval. TimeRouter needs about as much as CATS there (15.2 hours).

For the selection method itself, CATS needs more time than the others. Almost all of it is a one-off cost: the characteristics and the hyperparameters are chosen once on GIFT-Eval (24.5 hours) and kept for a new benchmark. On fev-bench, training CATS takes only 18 minutes.

CATS-Syn needs the least foundation model time: 1.6 hours, about nine times less than TimeRouter and fourteen times less than FairAMO. Training its selector takes about 35 minutes, including the generation of the series. It uses no past window of the target data. It is trained only once, so using it on fev-bench costs nothing more. TimeRouter is also trained only once, but on real series, and it still runs all four models at every forecast. TSOrchestra (released code) has the lowest cost among the methods fitted on the target data, because one past window is enough to start. In exchange, it runs all four models at every forecast and fits its weights again each time (Table~\ref{tab:2}).

\subsection{Ablation studies}\label{sec:5.3}

\subsubsection{The confidence rule}\label{sec:5.3.1}

The confidence rule (Section~\ref{sec:3.5}) decides how many models to run. If the highest probability is at least $T$, the selector runs that model only. Otherwise it runs the models whose probability is at least $c$ and blends them. Here $T$ is 0.51 on GIFT-Eval and 0.44 on fev-bench, and $c$ is 0.20 on both. We compare the rule with running only the most likely model and with running all four (Table~\ref{tab:4}).

\begin{table}[!htbp]
\centering
\caption{The confidence rule against its alternatives. Model inference time is the time to run the foundation models. Runs and times are averages. Lower is better. The best value of each column is in bold and the second best is underlined.}
\label{tab:4}
\tablefont
\begin{tabular}{lC{1.36cm}C{1.36cm}C{1.36cm}C{1.36cm}@{\hspace{4pt}}c@{\hspace{4pt}}C{1.36cm}C{1.36cm}C{1.36cm}C{1.36cm}}
\toprule
 & \multicolumn{4}{c}{\textbf{GIFT-Eval}} &  & \multicolumn{4}{c}{\textbf{fev-bench}} \\
\cmidrule(lr){2-5}\cmidrule(lr){7-10}
Variant & Model runs per test window & MASE & CRPS & Model inference time per test window (ms) &  & Model runs per test window & MASE & CRPS & Model inference time per test window (ms) \\
\midrule
\rowcolor[HTML]{EDEDED} \multicolumn{10}{l}{\textit{Without the confidence rule}} \\
\hspace*{0.6em}Most likely model only & \textbf{1} & 0.6903 & 0.4799 & \textbf{33.6} &  & \textbf{1} & 0.6365 & 0.5040 & \textbf{39.1} \\
\hspace*{0.6em}All four, equal weights & 4 & 0.6893 & 0.4772 & 176.3 &  & 4 & 0.6527 & 0.5047 & 181.5 \\
\hspace*{0.6em}All four, probability weights & 4 & 0.6808 & \second{0.4703} & 176.3 &  & 4 & \second{0.6331} & \second{0.4917} & 181.5 \\
\rowcolor[HTML]{EDEDED} \multicolumn{10}{l}{\textit{Other selection method, same candidate models}} \\
\hspace*{0.6em}TimeRouter* & 4 & \second{0.6770} & 0.4720 & 252.0 &  & 4 & 0.6391 & 0.4984 & 229.2 \\
\rowcolor[HTML]{EDEDED} \multicolumn{10}{l}{\textit{Proposed method}} \\
\rowcolor[HTML]{EAF1FA} \hspace*{0.6em}Confidence rule (CATS) & \second{2.32} & \textbf{0.6752} & \textbf{0.4667} & \second{85.9} &  & \second{2.94} & \textbf{0.6216} & \textbf{0.4872} & \second{116.1} \\
\bottomrule
\end{tabular}

\vspace{4pt}
\begin{minipage}{\textwidth}\notefont *The time of TimeRouter also includes the forecasts of the four models on the window before the first test window of each series; see Table~\ref{tab:2}.\end{minipage}
\end{table}

The rule has the lowest MASE and CRPS on both benchmarks. Running only the most likely model is cheaper, but the selector is often unsure, and its error is significantly higher on both metrics and both benchmarks: with 1.3 to 1.9 more models per window, the rule lowers the MASE from 0.6903 to 0.6752 on GIFT-Eval and from 0.6365 to 0.6216 on fev-bench. Running all four models does not help either, because it also blends models that the selector considers unlikely. Compared with the blend of all four weighted by probability, the rule takes 51\% less inference time on GIFT-Eval and 36\% less on fev-bench, and its MASE is significantly lower on both. Its CRPS is also significantly lower on GIFT-Eval; on fev-bench the difference is not significant. Section~\ref{sec:5.1} compares CATS with TimeRouter.

\subsubsection{Number of characteristics}\label{sec:5.3.2}

\begin{figure}[!htbp]
\centering
\includegraphics[width=1.00\textwidth]{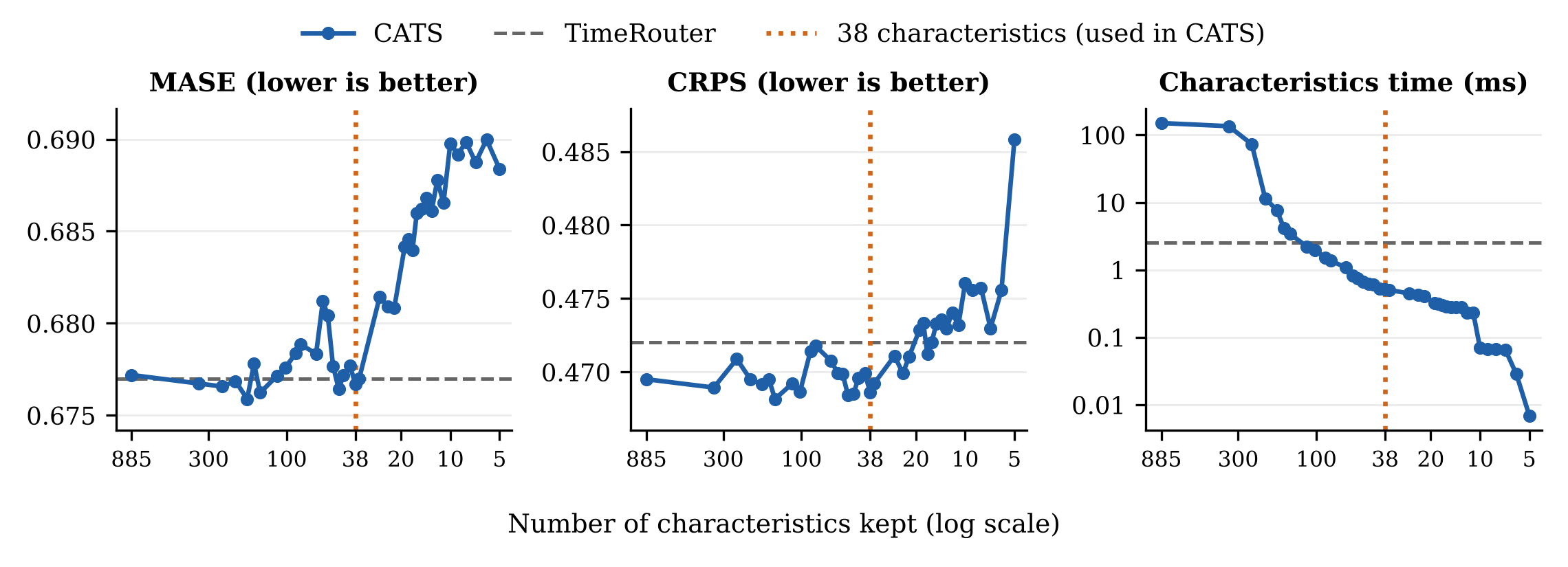}
\caption{CATS on GIFT-Eval as characteristics are removed, from 885 to 5. Each point is one selector. Left and middle: test error (the axes do not start at zero). Right: time to compute the characteristics, per test window (log scale). The horizontal axis is logarithmic.}
\label{fig:2}
\end{figure}

We start from 885 characteristics and remove the least useful for their cost, step by step (Section~\ref{sec:3.2}). CATS keeps the 38 characteristics that have the best validation score. Table~\ref{tab:5} compares them with the full set, and Figure~\ref{fig:2} shows every step. All steps use the same thresholds ($T = 0.39$, $c = 0.20$). The thresholds were tuned again after the elimination, which gives the final result of CATS in Table~\ref{tab:1} (0.6752 / 0.4667 with 2.32 models).

\begin{table}[!htbp]
\centering
\caption{CATS with all characteristics and with the 38 it keeps, on GIFT-Eval. Runs and times are averages. Lower is better. The best value of each column is in bold and the second best is underlined.}
\label{tab:5}
\tablefont
\begin{tabular}{lC{1.72cm}C{1.72cm}C{1.72cm}C{1.72cm}C{1.72cm}C{1.72cm}}
\toprule
Method & MASE & CRPS & Model runs per test window & Characteristics time per test window (ms) & Model inference time per test window (ms) & Total time per test window (ms)* \\
\midrule
\hspace*{0.6em}TimeRouter & \second{0.6770} & 0.4720 & 4 & \second{2.54} & 251.99 & 254.53 \\
\hspace*{0.6em}CATS, all 885 characteristics & 0.6772 & \second{0.4695} & \second{2.04} & 150.23 & \textbf{76.35} & \second{226.58} \\
\rowcolor[HTML]{EAF1FA} \hspace*{0.6em}CATS, 38 characteristics & \textbf{0.6767} & \textbf{0.4686} & \textbf{2.03} & \textbf{0.51} & \second{76.70} & \textbf{77.21} \\
\bottomrule
\end{tabular}

\vspace{4pt}
\begin{minipage}{\textwidth}\notefont *Characteristics and inference, without the selection step (0.04 ms for CATS and 0.15 ms for TimeRouter in Table~\ref{tab:2}).\end{minipage}
\end{table}

With 38 characteristics instead of 885, CATS keeps its accuracy (0.6767 against 0.6772 MASE, 0.4686 against 0.4695 CRPS) and runs the same number of models. The time to compute the characteristics falls from 150 ms to 0.5 ms per window, about 300 times less, and also below that of TimeRouter (2.5 ms). The total time per window falls by 66\%. Figure~\ref{fig:2} shows that most characteristics are not needed: down to 22, the MASE stays within 0.005 of the chosen point and the CRPS stays below that of TimeRouter. With fewer than 20, the MASE is 0.007 to 0.013 higher, while there is almost no time left to save. The 38 characteristics are therefore a good compromise between accuracy and cost. We did not repeat this analysis on fev-bench, because the 885 characteristics were not computed there.

The same elimination can also run on synthetic series only, so that no benchmark data is used before the test (Section~\ref{sec:3.4}). It keeps 25 characteristics. Trained on 10,000 synthetic series, this selector runs 1.8 models per window, and its error on GIFT-Eval is higher than that of CATS-Syn in Table~\ref{tab:1} by 0.005 MASE and 0.009 CRPS.

\subsubsection{Is the selector's confidence reliable?}\label{sec:5.3.3}

\begin{figure}[!htbp]
\centering
\includegraphics[width=1.00\textwidth]{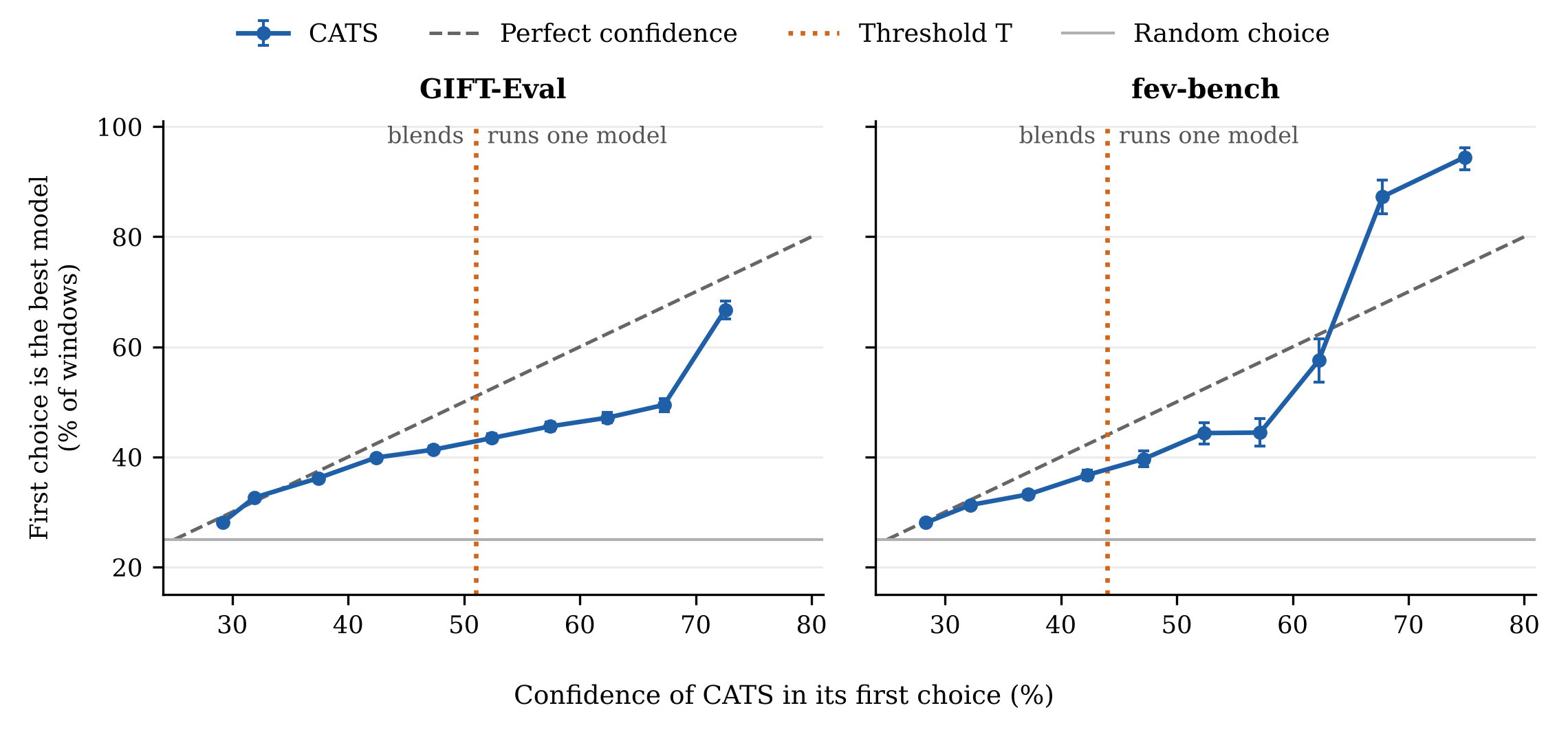}
\caption{How often the first choice of CATS is the best model, against its confidence, on the test windows. Each point groups the windows of similar confidence; the last point covers 70\% and above. On the dashed line, the confidence would be exactly right. Vertical bars are 95\% intervals (bootstrap over series).}
\label{fig:3}
\end{figure}

CATS runs a single model when its confidence, the highest probability, is at least $T$. This is only sensible if a higher confidence means that the first choice is more often the right one. We check this on the test windows of both benchmarks (366,912 on GIFT-Eval and 158,100 on fev-bench). We group the windows by confidence, and in each group we count how often the first choice is the best model, that is, the one with the lowest MASE of the four. A random choice would be right 25\% of the time. Figure~\ref{fig:3} shows the result, and Table~\ref{tab:6} gives the averages below and above the threshold $T$.

\begin{table}[!htbp]
\centering
\caption{Confidence of CATS and how often its first choice is the best model, below and above the threshold $T$, on the test windows. Each window counts once.}
\label{tab:6}
\tablefont
\begin{tabular}{lC{2.00cm}C{2.00cm}C{2.00cm}C{2.00cm}}
\toprule
Test windows & Windows & Share of windows (\%) & Average confidence (\%) & First choice is the best (\%) \\
\midrule
\rowcolor[HTML]{EDEDED} \multicolumn{5}{l}{\textit{GIFT-Eval (T = 0.51)}} \\
\hspace*{0.6em}Below T (blends) & 282,128 & 76.9 & 37.0 & 35.5 \\
\hspace*{0.6em}At or above T (runs one model) & 84,784 & 23.1 & 60.4 & 48.2 \\
\hspace*{0.6em}All windows & 366,912 & 100.0 & 42.4 & 38.4 \\
\midrule
\rowcolor[HTML]{EDEDED} \multicolumn{5}{l}{\textit{fev-bench (T = 0.44)}} \\
\hspace*{0.6em}Below T (blends) & 136,907 & 86.6 & 32.7 & 31.0 \\
\hspace*{0.6em}At or above T (runs one model) & 21,193 & 13.4 & 53.5 & 49.1 \\
\hspace*{0.6em}All windows & 158,100 & 100.0 & 35.5 & 33.4 \\
\bottomrule
\end{tabular}
\end{table}

On both benchmarks, the first choice is right more often as the confidence rises: from 28\% to 67\% of the windows on GIFT-Eval, and from 28\% to 94\% on fev-bench. When CATS runs a single model, its choice is the best one in 48\% of the windows on GIFT-Eval and 49\% on fev-bench, about twice the rate of a random choice. Below $T$, it is right in only 35\% and 31\% of the windows, and there CATS blends several models. The confidence therefore separates the easier choices from the harder ones, which is what the rule needs.

The confidence should not be read as an exact probability. On GIFT-Eval, CATS is too confident above 45\%: over the windows where it runs one model, its confidence is 60\% on average, against 48\% of correct choices. On fev-bench the two are closer (53\% against 49\%), and above 65\% the first choice is right more often than announced, although this concerns only 1.7\% of the windows. This does not affect the rule directly, because $T$ is chosen from the forecast error on validation windows and not from the value of the probability. We also tried to correct the confidence with past windows, and it did not improve the forecasts on either benchmark. The gap between the two sides of $T$ also depends on how windows are averaged: if each configuration or task counts equally, the first choice is right in 63\% of the windows above $T$ and 32\% below on GIFT-Eval, but in 38\% and 32\% on fev-bench.

\subsubsection{Can the cost be reduced further?}\label{sec:5.3.4}

\begin{figure}[!htbp]
\centering
\includegraphics[width=0.88\textwidth]{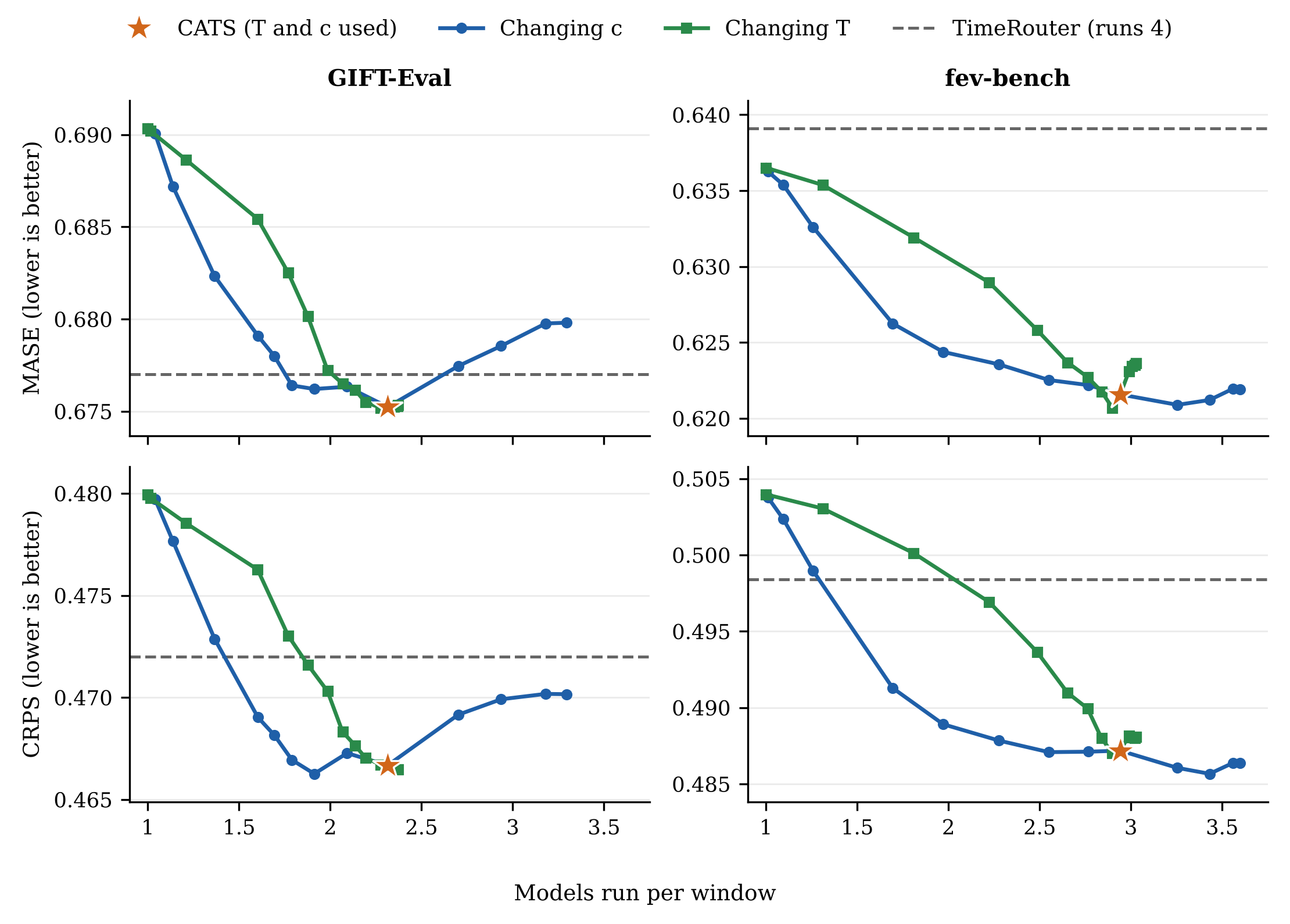}
\caption{Test error against the number of models run per window. Blue: $c$ goes from 0 (right) to 0.50 (left) and $T$ stays fixed. Green: $T$ goes from always blending (right) to always one model (left) and $c$ stays fixed. The star is CATS with the thresholds used in the paper. The vertical axes do not start at zero.}
\label{fig:4}
\end{figure}

CATS runs 2.32 models per window on GIFT-Eval and 2.94 on fev-bench. Two thresholds control this number. Lowering $T$ sends more windows to a single model, and raising $c$ removes the less likely models from the blend. We ask whether other values would run fewer models with the same accuracy. On the validation windows, no cheaper pair of values keeps both MASE and CRPS. We therefore took the cheapest pair that loses at most 0.5\% on each metric on validation, and measured it on the test windows (Table~\ref{tab:7}). Figure~\ref{fig:4} shows what happens on the test windows when one threshold moves and the other stays fixed.

\begin{table}[!htbp]
\centering
\caption{CATS with cheaper thresholds. The cheaper values are $T = 0.40$, $c = 0.20$ on GIFT-Eval and $T = 0.44$, $c = 0.25$ on fev-bench. Model inference time is the time to run the foundation models. Runs and times are averages. Lower is better. The best value of each column is in bold and the second best is underlined.}
\label{tab:7}
\tablefont
\begin{tabular}{lC{1.36cm}C{1.36cm}C{1.36cm}C{1.36cm}@{\hspace{4pt}}c@{\hspace{4pt}}C{1.36cm}C{1.36cm}C{1.36cm}C{1.36cm}}
\toprule
 & \multicolumn{4}{c}{\textbf{GIFT-Eval}} &  & \multicolumn{4}{c}{\textbf{fev-bench}} \\
\cmidrule(lr){2-5}\cmidrule(lr){7-10}
Method & Model runs per test window & MASE & CRPS & Model inference time per test window (ms) &  & Model runs per test window & MASE & CRPS & Model inference time per test window (ms) \\
\midrule
\rowcolor[HTML]{EDEDED} \multicolumn{10}{l}{\textit{Other selection method, same candidate models}} \\
\hspace*{0.6em}TimeRouter* & 4 & 0.6770 & 0.4720 & 252.0 &  & 4 & 0.6391 & 0.4984 & 229.2 \\
\rowcolor[HTML]{EDEDED} \multicolumn{10}{l}{\textit{Proposed method}} \\
\rowcolor[HTML]{EAF1FA} \hspace*{0.6em}CATS, cheaper thresholds & \textbf{2.07} & \second{0.6765} & \second{0.4683} & \textbf{77.9} &  & \textbf{1.69} & \second{0.6262} & \second{0.4913} & \textbf{64.2} \\
\rowcolor[HTML]{EAF1FA} \hspace*{0.6em}CATS & \second{2.32} & \textbf{0.6752} & \textbf{0.4667} & \second{85.9} &  & \second{2.94} & \textbf{0.6216} & \textbf{0.4872} & \second{116.1} \\
\bottomrule
\end{tabular}

\vspace{4pt}
\begin{minipage}{\textwidth}\notefont *The time of TimeRouter also includes the forecasts of the four models on the window before the first test window of each series; see Table~\ref{tab:2}.\end{minipage}
\end{table}

Running fewer models costs accuracy. On GIFT-Eval, the cheaper thresholds save 9\% of the inference time. The MASE does not change significantly, but the CRPS becomes significantly worse, and the advantage over TimeRouter in CRPS is lost. On fev-bench, they save 45\% of the inference time, and both metrics become significantly worse. Even so, on both benchmarks this cheaper version is not significantly different from TimeRouter on either metric, with about half of its models or fewer. It is therefore an option when time matters more than the last gain in accuracy. For CATS-Syn, the same procedure leads to a single model, with a clearly higher error.

Figure~\ref{fig:4} shows that $c$ is the better threshold to change. For the same number of models, raising $c$ gives a lower error than lowering $T$, because it only drops unlikely models from the blend, while lowering $T$ removes the blend from uncertain windows. The error changes little at first and then rises quickly below about 1.7 models. Running more models does not help much either: on GIFT-Eval the error even increases when $c$ is lowered, and on fev-bench it stays almost flat. The thresholds of CATS are thus close to the lowest error on both benchmarks. A slightly higher $c$ could still save some time. With $c = 0.22$, CATS would run 1.91 models on GIFT-Eval and 2.55 on fev-bench, without a significant difference on either metric. We do not adopt this value, because it is read from the test windows, and our validation grid went directly from 0.20 to 0.25.

\subsubsection{A learned gate for blending}\label{sec:5.3.5}

CATS uses the threshold $T$ to decide between running one model and blending several. We ask whether a trained model would decide better. We replace $T$ with a gate, a second XGBoost classifier that predicts, for each window, whether the blend will have a lower error than the first choice alone. Its inputs are the characteristics and four numbers computed from the probabilities of the selector: the highest one, the second one, their difference, and the entropy. The gate returns a score between 0 and 1. CATS blends when the score reaches a cutoff (0.48 on GIFT-Eval, 0.52 on fev-bench), and runs only the first choice otherwise. The gate is trained on the same windows as the selector, and its settings, including the cutoff, are chosen on the validation windows with the procedure of Section~\ref{sec:5.3.4}.

\begin{table}[!htbp]
\centering
\caption{CATS with the threshold $T$ and with a learned gate. On GIFT-Eval, no gate kept the accuracy of CATS on validation, so the gate shown is the cheapest one within 0.5\%. Model inference time is the time to run the foundation models. Runs and times are averages. Lower is better. The best value of each column is in bold and the second best is underlined.}
\label{tab:8}
\tablefont
\begin{tabular}{lC{1.36cm}C{1.36cm}C{1.36cm}C{1.36cm}@{\hspace{4pt}}c@{\hspace{4pt}}C{1.36cm}C{1.36cm}C{1.36cm}C{1.36cm}}
\toprule
 & \multicolumn{4}{c}{\textbf{GIFT-Eval}} &  & \multicolumn{4}{c}{\textbf{fev-bench}} \\
\cmidrule(lr){2-5}\cmidrule(lr){7-10}
Method & Model runs per test window & MASE & CRPS & Model inference time per test window (ms) &  & Model runs per test window & MASE & CRPS & Model inference time per test window (ms) \\
\midrule
\rowcolor[HTML]{EDEDED} \multicolumn{10}{l}{\textit{Other selection method, same candidate models}} \\
\hspace*{0.6em}TimeRouter* & 4 & \second{0.6770} & 0.4720 & 252.0 &  & 4 & 0.6391 & 0.4984 & 229.2 \\
\rowcolor[HTML]{EDEDED} \multicolumn{10}{l}{\textit{Proposed method}} \\
\rowcolor[HTML]{EAF1FA} \hspace*{0.6em}CATS, learned gate & \textbf{2.00} & 0.6799 & \second{0.4699} & \textbf{75.1} &  & \textbf{2.54} & \second{0.6235} & \second{0.4898} & \textbf{99.2} \\
\rowcolor[HTML]{EAF1FA} \hspace*{0.6em}CATS, threshold T & \second{2.32} & \textbf{0.6752} & \textbf{0.4667} & \second{85.9} &  & \second{2.94} & \textbf{0.6216} & \textbf{0.4872} & \second{116.1} \\
\bottomrule
\end{tabular}

\vspace{4pt}
\begin{minipage}{\textwidth}\notefont *The time of TimeRouter also includes the forecasts of the four models on the window before the first test window of each series; see Table~\ref{tab:2}.\end{minipage}
\end{table}

The gate does not improve CATS. On fev-bench, it saves 15\% of the inference time, and the small increase of both errors is not significant. On GIFT-Eval, it saves 13\%, but both errors become significantly higher, and the MASE is above that of TimeRouter. For CATS-Syn, the same procedure leads to a single model, with a clearly higher error. The reason is that the gate is not good at its task. On the validation windows, its AUC is 0.65 on GIFT-Eval and 0.58 on fev-bench, where 0.5 is a random guess and 1 is perfect. The characteristics say which model is likely to be the best, but they say little about when a blend will beat it.

\begin{figure}[!htbp]
\centering
\includegraphics[width=0.88\textwidth]{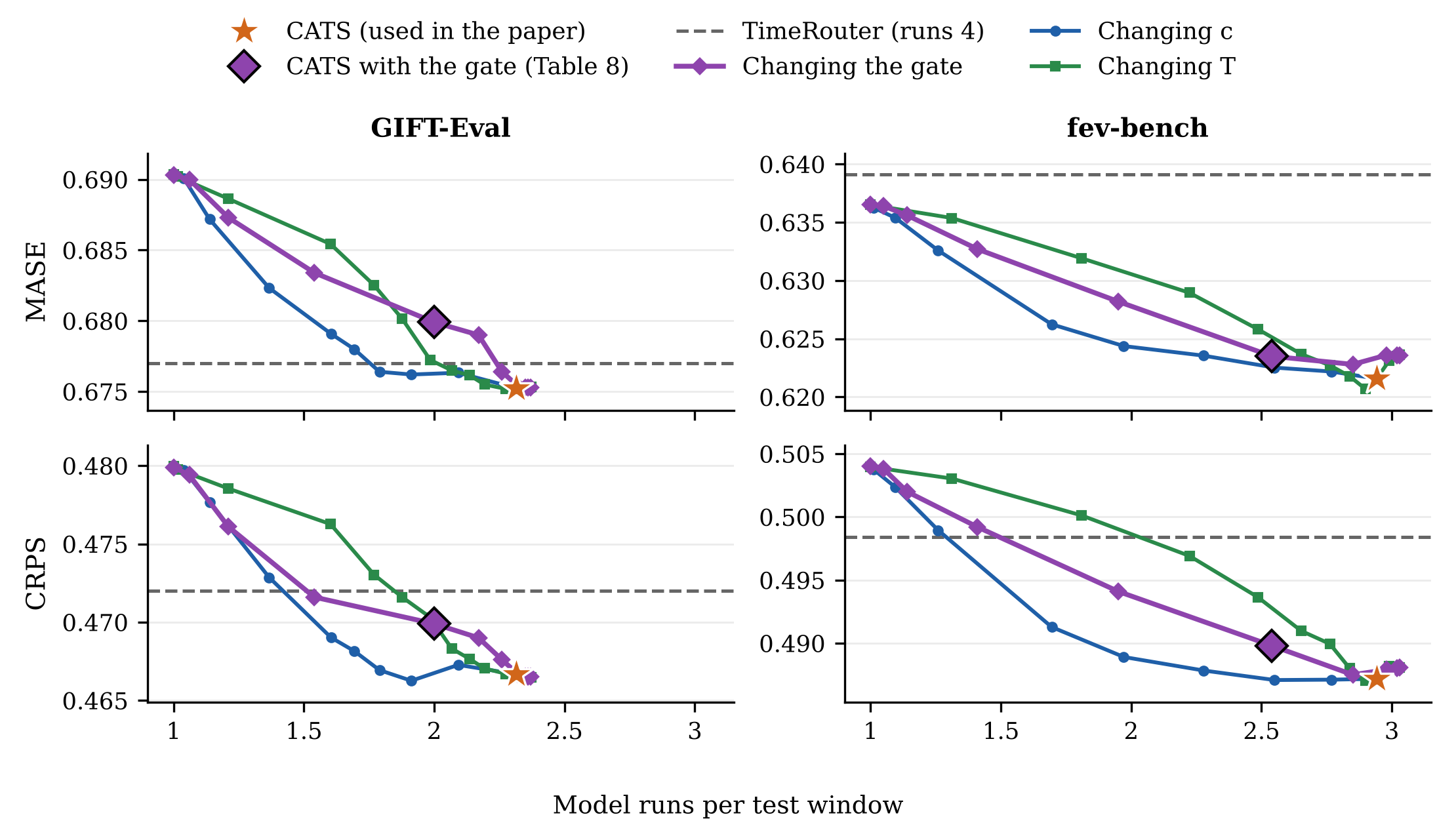}
\caption{Test error against the number of model runs, with the learned gate and with the thresholds (lower is better). Purple: the gate, from always blending (right) to always one model (left). Blue and green: $c$ or $T$ changes, as in Figure~\ref{fig:4}. The star is CATS as used in the paper. The vertical axes do not start at zero.}
\label{fig:5}
\end{figure}

Figure~\ref{fig:5} compares the gate with the thresholds for the same number of model runs. The gate does better than lowering $T$ when few models are run, but raising $c$, which needs no training, gives a lower or equal error on both benchmarks. A second model therefore adds training and complexity without any benefit, and we keep the threshold.

\subsubsection{Number of synthetic series}\label{sec:5.3.6}

\begin{figure}[!htbp]
\centering
\includegraphics[width=1.00\textwidth]{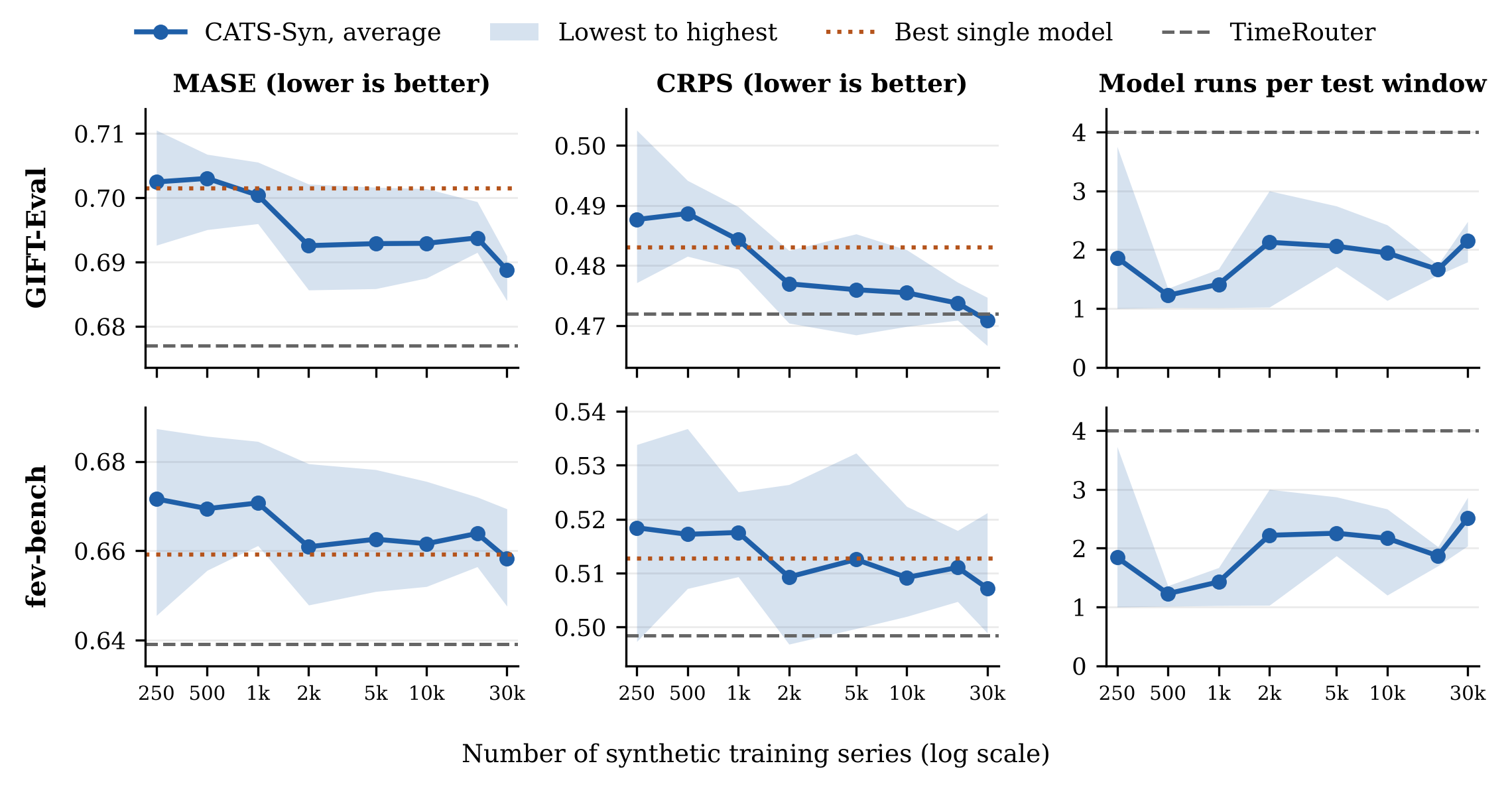}
\caption{CATS-Syn by number of synthetic training series. Line: average of five samples of series. Band: lowest to highest. Above 12,000 series, the samples share some of their series. The best single model is FlowState for the MASE on GIFT-Eval and PatchTST-FM elsewhere. The error axes do not start at zero.}
\label{fig:6}
\end{figure}

How many synthetic series does CATS-Syn need? We train it on 250 to 30,000 series and repeat each size on five random samples of series (Figure~\ref{fig:6}). Everything else stays the same.

About 2,000 synthetic series are enough for most of the gain. On GIFT-Eval, the average MASE is 0.70 with 1,000 series or fewer, close to the best single model (0.7015), and at most 0.694 from 2,000 series on. On fev-bench, the error also drops at 2,000 series, but the gain is smaller. The average error is lowest with 30,000 series on both benchmarks, and it is then below that of every single model, although only slightly for the MASE on fev-bench (0.658 against 0.659). CATS-Syn then runs 2.2 and 2.5 models per window, against 4 for TimeRouter, which keeps a lower MASE.

The result also depends on the sample. At the same size, from 2,000 series on, the MASE changes by up to 0.017 on GIFT-Eval and 0.032 on fev-bench. The samples with a high error are mostly those whose tuned thresholds run few models. The selector of Table~\ref{tab:1} is the best of the five samples of 30,000 series: its MASE is 0.6840 and 0.6476, against 0.6888 and 0.6583 on average.

\subsubsection{Adding synthetic series to past data}\label{sec:5.3.7}

Does CATS gain from synthetic series when past data of the benchmark is available? We add 10,000 to 60,000 synthetic series, or the past data of the other benchmark, to its training data (Table~\ref{tab:9}).

\begin{table}[!htbp]
\centering
\caption{CATS trained on past data, with and without extra training data. Rows with a plus sign add synthetic series to the past data named above them. Model runs are averages. Lower is better. The best value of each column is in bold and the second best is underlined.}
\label{tab:9}
\tablefont
\begin{tabular}{lC{1.50cm}C{1.50cm}C{1.50cm}@{\hspace{4pt}}c@{\hspace{4pt}}C{1.50cm}C{1.50cm}C{1.50cm}}
\toprule
 & \multicolumn{3}{c}{\textbf{GIFT-Eval}} &  & \multicolumn{3}{c}{\textbf{fev-bench}} \\
\cmidrule(lr){2-4}\cmidrule(lr){6-8}
Method & Model runs per test window & MASE & CRPS &  & Model runs per test window & MASE & CRPS \\
\midrule
\rowcolor[HTML]{EDEDED} \multicolumn{8}{l}{\textit{Other selection method, same candidate models}} \\
\hspace*{0.6em}TimeRouter & 4 & 0.6770 & 0.4720 &  & 4 & 0.6391 & 0.4984 \\
\rowcolor[HTML]{EDEDED} \multicolumn{8}{l}{\textit{Proposed method, trained on synthetic series only}} \\
\rowcolor[HTML]{EAF1FA} \hspace*{0.6em}30,000 synthetic series (CATS-Syn) & 2.48 & 0.6840 & \textbf{0.4667} &  & 2.86 & 0.6476 & 0.4989 \\
\rowcolor[HTML]{EDEDED} \multicolumn{8}{l}{\textit{Proposed method, trained on past data}} \\
\rowcolor[HTML]{EAF1FA} \hspace*{0.6em}Past data of the tested benchmark* & \second{2.37} & 0.6752 & 0.4679 &  & 2.95 & \textbf{0.6246} & 0.4871 \\
\rowcolor[HTML]{EAF1FA} \hspace*{1.6em}+ 10,000 synthetic series* & \textbf{2.34} & 0.6746 & \second{0.4674} &  & 2.98 & \textbf{0.6246} & \textbf{0.4854} \\
\rowcolor[HTML]{EAF1FA} \hspace*{1.6em}+ 30,000 synthetic series* & \textbf{2.34} & \second{0.6741} & 0.4690 &  & 2.76 & 0.6261 & 0.4898 \\
\rowcolor[HTML]{EAF1FA} \hspace*{1.6em}+ 60,000 synthetic series* & 2.93 & \textbf{0.6731} & \second{0.4674} &  & \second{2.71} & \second{0.6260} & 0.4880 \\
\rowcolor[HTML]{EAF1FA} \hspace*{0.6em}Past data of both benchmarks* & 2.91 & 0.6763 & 0.4685 &  & \textbf{1.78} & 0.6275 & 0.4882 \\
\rowcolor[HTML]{EAF1FA} \hspace*{1.6em}+ 30,000 synthetic series* & 3.02 & 0.6758 & 0.4678 &  & 2.92 & 0.6264 & \second{0.4869} \\
\bottomrule
\end{tabular}

\vspace{4pt}
\begin{minipage}{\textwidth}\notefont *These selectors use 37 characteristics, without the domain, which synthetic series do not have, and slightly different rules to set the number of boosting rounds and the thresholds. The first one therefore differs a little from CATS in Table~\ref{tab:1}: its CRPS on GIFT-Eval is 0.001 higher, and the other differences are not significant.\end{minipage}
\end{table}

Extra training data brings no significant gain. On both benchmarks, none of the five variants differs significantly from past data alone, in MASE or in CRPS, and the MASE changes by at most 0.003. Past data remains the better choice when it exists: it gives a lower MASE than synthetic series alone on both benchmarks. Synthetic series are therefore useful to replace past data, not to complete it.

\subsubsection{Matched or generic synthetic series}\label{sec:5.3.8}

\begin{figure}[!htbp]
\centering
\includegraphics[width=1.00\textwidth]{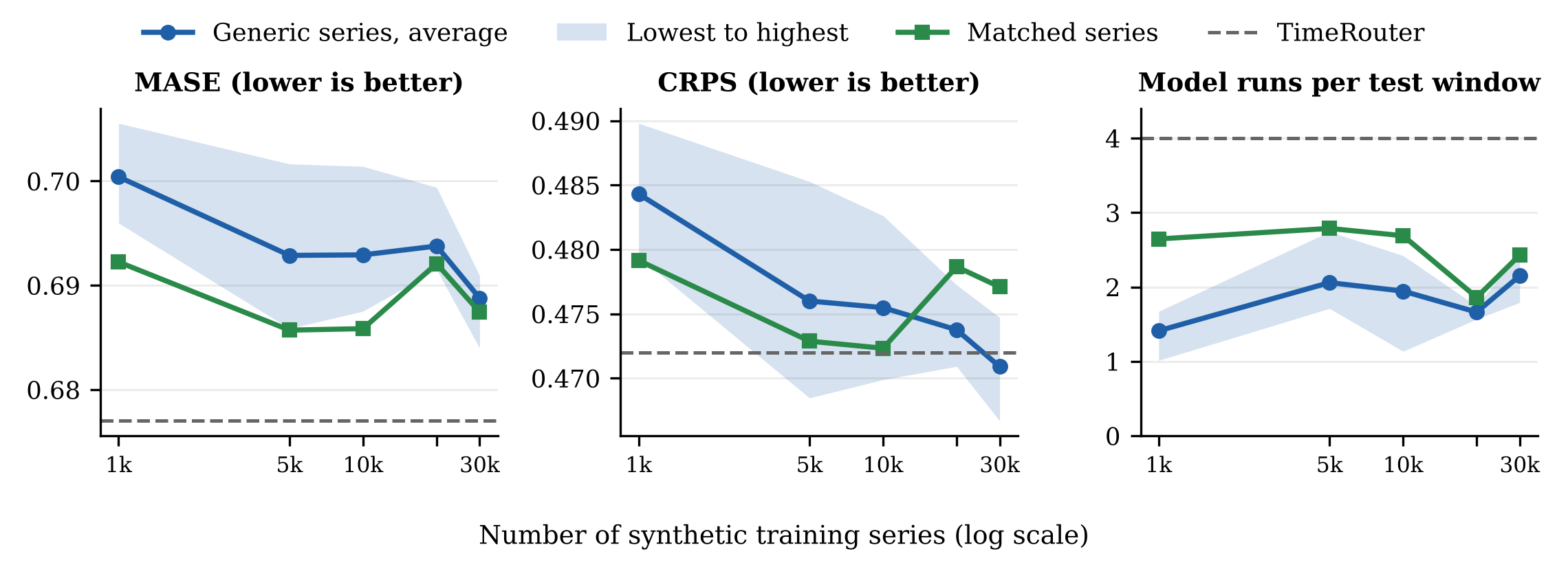}
\caption{CATS-Syn on GIFT-Eval, trained on generic or on matched synthetic series. Generic: average and range of five samples of series, as in Figure~\ref{fig:6}. Matched: one training per size. The error axes do not start at zero.}
\label{fig:7}
\end{figure}

Should synthetic series imitate the benchmark? We compare two kinds of series (Figure~\ref{fig:7}). Generic series have random parameters. Matched series are generated so that their characteristics follow those of GIFT-Eval (Section~\ref{sec:3.4}). The characteristics and the tuning rules are the same.

Matching brings no clear gain at the size we use. With 10,000 series or fewer, matched series give a lower error than the average of the generic ones. With 20,000 and 30,000 series, the MASE is similar, but the CRPS is higher (0.477 against 0.471 at 30,000). Matched series were trained only once per size, and their thresholds are tuned on more configurations (19 against 3), so small differences should be read with care. Generic series also need no data from the target and can serve for any benchmark. We therefore use generic series.

\section{Discussion}\label{sec:6}

\textbf{What the results support.} With the same four models, CATS is much faster than the selection methods that run every model, and none of them is significantly more accurate. It takes about a third of the forecasting time of TimeRouter and TSOrchestra (released code) on GIFT-Eval, and about half on fev-bench. It is significantly better than both in CRPS on GIFT-Eval, and than TimeRouter in MASE on fev-bench. The other differences with these two methods are not significant. FairAMO always runs a single model and is faster than CATS, but its CRPS on GIFT-Eval is significantly higher; the other differences are not significant. Deciding from the characteristics of the series, before running any model, therefore saves time without a significant loss of accuracy.

\textbf{Which version to use.} When past data of the target series is available, CATS is the better choice: its MASE is lower than that of CATS-Syn on both benchmarks, significantly so on fev-bench. It needs the forecasts of the four models on two past windows per series, one for training and one for tuning. When there is no past data, or when running the models on it costs too much, CATS-Syn can be used directly. It needs no target data for training, it is trained only once, and it does not differ significantly from TimeRouter on either benchmark in Table~\ref{tab:1}. Its characteristics were chosen on GIFT-Eval, so only fev-bench tests it on a benchmark that was not used to build it.

\textbf{Limits of the experiments.} All our runs use one set of four candidate models. With more models, or with models of more unequal quality, both the accuracy and the time saved could change. The methods quoted from the leaderboard use other models and are not directly comparable with ours. Multivariate series are treated as separate series and covariates are ignored, so we do not know how the selector would behave with models that use them. Some of the pretrained models may also have seen GIFT-Eval training data. All the methods we ran share the same forecasts, so this would affect them all, but their errors could be higher on new data.

\textbf{Limits of the results.} CATS-Syn depends on the sample of synthetic series. Over five samples of 30,000 series, its MASE is 0.6888 on GIFT-Eval and 0.6583 on fev-bench on average, against 0.6840 and 0.6476 for the sample of Table~\ref{tab:1} (Section~\ref{sec:5.3.6}). CATS itself was trained once. Finally, the significance tests are not corrected for multiple comparisons, and a tie does not prove that two methods are equal (Section~\ref{sec:4.4}).

\section{Conclusion}\label{sec:7}

We have presented CATS, a selector that chooses among time series foundation models from the characteristics of each series, before running any of them. It runs a single model when it is confident and a small blend otherwise. On GIFT-Eval and fev-bench, with the same four candidate models as TimeRouter, it runs 2.3 and 2.9 models per window on average, and takes 66\% and 50\% less time than TimeRouter. CATS has the lowest MASE of all the compared methods on both benchmarks. It is significantly better than TimeRouter and TSOrchestra (released code) in CRPS on GIFT-Eval, and than TimeRouter in MASE on fev-bench. Removing the characteristics that are not worth their cost makes them about 300 times faster to compute, with no loss of accuracy on GIFT-Eval. CATS-Syn, trained on synthetic series only, needs no target data for training. In our main comparison, its MASE and CRPS are lower than those of each candidate model on both benchmarks, but training on past data remains better when such data exists. In the ablation studies, neither cheaper thresholds, nor a learned gate, nor extra synthetic series improved CATS. Future work includes larger and more diverse sets of models, a joint treatment of multivariate series, and a selector that also takes the measured time of each model into account.

\textbf{Code availability.} Our code is available at \url{https://github.com/bilelBenziane/cats-forecasting}.

\textbf{Conflict of interest.} This work is a personal research project, carried out by the authors outside their employment and without external funding. Its sole purpose is to understand how time series forecasting models behave and how to choose among them. The authors are employed by GENERIX, which had no role in the design of the study, the analysis of the results or the writing of the paper. The views expressed are those of the authors alone. The authors declare no other competing interests.

\end{document}